\PassOptionsToPackage{no-math}{fontspec}
\documentclass[a4paper,fleqn]{template/cas-dc}
\usepackage{fontspec}
\usepackage[english]{babel}
\usepackage[numbers,sort]{natbib}
\usepackage{mathtools}
\usepackage{xurl}
\usepackage{algpseudocode}
\newcounter{algorithm}
\usepackage{tikz}
\usetikzlibrary{arrows.meta,positioning,fit,calc}
\usepackage{enumitem}
\usepackage{placeins}
\usepackage{stfloats}
\makeatletter
\def\@dbflt#1{\@ifnextchar[{\@xdblfloat{#1}}{%
  \edef\reserved@a{\noexpand\@xdblfloat{#1}[\csname fps@#1\endcsname]}\reserved@a}}
\makeatother
\NewDocumentEnvironment{colsiWideTable}{}{\begin{table*}[pos=tb]\centering\small}{\end{table*}}
\NewDocumentEnvironment{colsiWideFigure}{}{\begin{figure*}[pos=!tb,abovecap=4pt,belowcap=4pt]\centering\small}{\end{figure*}}
\renewcommand{\dblfloatpagefraction}{.9}
\renewcommand{\floatpagefraction}{.9}
\renewcommand{\dbltopfraction}{.9}
\renewcommand{\topfraction}{.9}
\renewcommand{\bottomfraction}{.65}
\renewcommand{\textfraction}{.1}
\makeatletter
\interdisplaylinepenalty=\@M
\makeatother
\newcommand{\methodname}{CoLSI-Net}
\newcommand{\paperfigurewidth}{0.98\textwidth}

\renewcommand{\abstractname}{Abstract}

\newfontfamily\colsiTableFont{CharisSIL}[
  Extension=.ttf, UprightFont=*-Regular, BoldFont=*-Bold,
  ItalicFont=*-Italic, BoldItalicFont=*-BoldItalic]
\newcommand{\colsiTableBody}{%
  \small\colsiTableFont
  \setlength{\tabcolsep}{3.25pt}%
  \renewcommand{\arraystretch}{1.10}}
\makeatletter
\AddToHook{shipout/lastpage}{\immediate\write\@auxout{\string\csxdef{lastpage}{\thepage}}}
\makeatother

\renewcommand{\sssectionfont}{\rmfamily\fontsize{10.5pt}{12pt}\bfseries\upshape\selectfont}

\renewcommand{\printorcid}{}

\begin{document}
\let\WriteBookmarks\relax
\def\floatpagepagefraction{1}
\def\textpagefraction{.001}
\shorttitle{CoLSI for cooperative UAV landing and surface tilt estimation}
\shortauthors{Z. Wang et al.}
\title[mode=title]{CoLSI: A benchmark for cooperative UAV landing perception and surface tilt estimation}
\author[1]{Zhongtian Wang}
\ead{midsky@nuaa.edu.cn}
\author[1]{Yiquan Wu}
\cormark[1]
\ead{wyqimage@nuaa.edu.cn}
\author[1]{Shipeng Zhou}
\ead{zssnuaa@nuaa.edu.cn}
\affiliation[1]{organization={College of Electronic and Information Engineering, Nanjing University of Aeronautics and Astronautics},city={Nanjing},postcode={211106},country={China}}
\cortext[1]{Corresponding author.}

\begin{abstract}
Cooperative unmanned aerial vehicle (UAV) landing requires identifying target markers and measuring the tilt of their supporting surfaces. Perspective and camera pose create ambiguity between appearance and physical slope, while inclined contact introduces risks of sliding, overturning, and rotor strikes.
We introduce CoLSI, the first benchmark for jointly perceiving the class, complete visible region, and gravity-referenced tilt of multiclass cooperative markers with unknown instance-specific geometric templates. Given a single RGB image, camera intrinsics, and reliable gravity, the task outputs marker classes, visible masks, surface tilt, and slope levels.
The CoLSI dataset contains 15,400 simulated images with semantic and geometric ground truth for quantitative evaluation and 8,093 real images of markers and calibration scenes. $\mathrm{F1}@5^\circ$ and failure-penalized mean absolute error (MAE90) integrate region matching, classification, angular error, and object failures.
We propose CoLSI-Net, which uses Cycle-consistent Feature Alignment (CFA) for shallow-to-deep correspondence and Quality--Semantic Fusion (QSF) for dynamic support. Consistency-guided Cross-scale Support Attention (CCSA) couples correspondence context with candidate priors.
The network connects to frozen MoGe-3, ConvNeXt-Tiny, and a residual multilayer perceptron (MLP) to form a complete tilt-perception baseline. On the CoLSI dataset, foreground mean intersection over union (mIoU), joint $\mathrm{F1}@5^\circ$, and MAE90 reach 98.72\%, 83.26\%, and $3.39^\circ$, respectively.
CoLSI connects cooperative marker recognition with landing-surface measurement, providing dedicated data, a baseline, and evaluation protocols for slope-aware perception.
\end{abstract}

\maketitle

\section{Introduction}\label{sec:introduction}
Advances in visual perception and autonomous flight have improved unmanned aerial vehicle (UAV) navigation in complex environments, target localization, and automated recovery. Learning methods based on onboard perception have enabled high-speed flight in natural environments, and vision-based landing systems have been applied to recovery on moving platforms and urban search and rescue~\citep{loquercio2021wild,falanga2017landing,mittal2019autoland}. These developments allow UAVs to detect targets, approach them, and follow landing guidance. Surface tilt perception for cooperative landing remains an open area of research: a clearly marked landing surface may be inclined, and the same pattern can appear on planes with different slopes. Quantifying the physical slope before landing is therefore a key perceptual requirement for progressing from target recognition to surface contact.

Once the location and class of a target marker are known, the slope of its supporting surface still needs to be determined. Landing-site selection and descent decisions rely on environmental information from sensors~\citep{ariante2022slad}, while surface tilt describes the orientation of the target plane relative to the horizontal. Camera pitch and perspective projection alter marker appearance, producing different image shapes for the same surface tilt and complicating slope estimation. If an inclined surface is mistaken for a near-horizontal one, the landing-gear contact sequence, impact, and thrust direction can jointly affect vehicle stability, creating risks of sliding, rebound, or overturning~\citep{bass2020reverse,ni2022stability}. The relative attitude of the vehicle and the inclined surface also changes rotor clearance and the likelihood of ground contact~\citep{lesak2022radar}. Pre-landing perception therefore needs to associate marker class, visible region, and physical tilt, providing object-level geometry for slope classification, target selection, and subsequent control. This information can also support remote slope assessment during beyond-visual-line-of-sight operations.

We introduce the CoLSI benchmark to study surface tilt estimation for cooperative UAV landing, connecting marker recognition with geometric measurement of the supporting surface. Related research follows several technical approaches. AprilTag and ArUco use coded patterns and predefined corner relationships to estimate camera-relative pose~\citep{wang2016apriltag2,garrido2014aruco}. URA-YOLO and its ULMD dataset address landing-marker detection across poses~\citep{qiu2025ura}, while pre-positioned reflectors and millimeter-wave ranging support platform tilt estimation~\citep{iizuka2023inclination}. For landing surfaces, laser-camera systems measure the relative orientation of inclined platforms, and monocular multitask methods jointly estimate semantics, depth, and slope~\citep{dougherty2014laser,zhang2025monocularlanding}. SafeUAV jointly estimates depth and horizontal, vertical, and other surface classes to identify potential landing regions; its discrete surface description provides no continuous tilt output for individual cooperative markers~\citep{marcu2018safeuav}. VisLanding segments safe landing regions using depth and surface normals. Its binary safe/unsafe prediction leaves the object-level association between cooperative marker class, visible region, and surface tilt unspecified~\citep{tan2025vislanding}. UAV-LID provides bounding boxes and tilt annotations for candidate landing surfaces such as unmarked rooftops. Its box representation omits the joint description of cooperative marker classes and pixel-level visible regions~\citep{uavlid2026}. Cooperative landing requires identifying the marker class, the visible extent used for measurement, and the tilt of the corresponding supporting surface. To our knowledge, CoLSI is the first object-level landing-perception task that jointly outputs classes, complete visible masks, and gravity-referenced tilt for multiclass cooperative markers with unknown instance-specific geometric templates. It takes a single RGB image, camera intrinsics, and reliable gravity as input, converts tilt into per-object slope levels, and jointly evaluates the correctness of class, region, and tilt predictions.

CoLSI provides dedicated data and scoring protocols to supervise and evaluate these object attributes together. UAVid offers pixel-level semantics from UAV viewpoints, and WildUAV provides images paired with depth and camera poses~\citep{lyu2020uavid,florea2021wilduav}. Our task associates the class, complete visible mask, local planar support, and gravity-referenced tilt of each object across seven cooperative marker classes. Fully negative images are retained to assess false positives. The complete visible region includes both the pattern and the base color of the marker board, with occlusions handled according to actual visibility. The dataset contains 23,493 images: 15,400 simulated images provide semantic and geometric ground truth with fixed splits, and 8,093 real images form marker and calibration subsets. These components support quantitative comparison, real-image response analysis, and geometric analysis. The object definition also determines the scope of evaluation. Targets that reach regression may yield small angular errors, while objects missed or misclassified by the front end affect the overall landing-perception task. CoLSI therefore uses joint F1 and failure-penalized MAE90. The joint metric requires simultaneous satisfaction of spatial matching, class, and angular-error criteria. The error metric uses all ground-truth objects as its denominator and combines valid angular errors with penalties for missed detections, incorrect classes, and invalid tilt estimates. Together, these metrics account for both the accuracy of successful outputs and object failures in full-task evaluation.

Within this task and evaluation framework, the complete visible region connects marker recognition with tilt estimation. Internal patterns, board outlines, and occlusion boundaries coexist, while perspective compresses local detail. Region-recovery errors also alter the sampling support for geometry and the content of RGB crops. The network must therefore combine shallow spatial information with deep class context to organize object support. Multiscale convolution, semantic-shape interaction, cross-layer correspondence, and dynamic sampling provide foundations for this process~\citep{guo2022segnext,takikawa2019gatedscnn,li2020sfnet,zhu2021deformabledetr,chen2021sbepnet,wang2024gmnet}. Temporal cycle consistency in video correspondence~\citep{wang2019timecycle} further motivates using round-trip relationships between shallow and deep features of the same image to regulate feature transfer. We propose CoLSI-Net, which establishes bidirectional correspondence through Cycle-consistent Feature Alignment (CFA), organizes dynamic cross-scale support through Quality--Semantic Fusion (QSF), and couples correspondence context with candidate consistency priors through Consistency-guided Cross-scale Support Attention (CCSA). Support selection and region refinement thus use the same correspondence relationships. The recovered visible regions support the extraction of depth, normals, and local three-dimensional structure from monocular geometry models~\citep{metric3dv2,moge3}. Expressing regional normals and gravity in the same camera coordinate system establishes the horizontal reference for surface tilt. The complete baseline combines MoGe-3 geometry, ConvNeXt-Tiny appearance features~\citep{liu2022convnext}, and a residual MLP. All segmentation front ends share the frozen tilt module, enabling consistent evaluation of the relationships among region recovery, object failures, and angular predictions. We evaluate the full task on the CoLSI dataset and analyze each stage through segmentation, geometry, and given-region tilt comparisons, real-image responses, and error decomposition. Our main contributions are as follows.
\begin{enumerate}[leftmargin=*,itemsep=2pt]
 \item \textbf{We present the first study of joint object-level surface tilt perception for cooperative landing and establish the CoLSI benchmark.} For multiclass cooperative markers with unknown instance-specific geometric templates, the task jointly outputs class, complete visible mask, and gravity-referenced tilt, followed by per-object slope descriptions. This defines a task and comparison protocol for pre-landing surface assessment.
 \item \textbf{We construct the dedicated CoLSI dataset and design two object-level evaluation metrics.} The dataset contains seven marker classes and 23,493 images. Simulated ground truth supports quantitative comparison, while real markers and calibration scenes support response and geometric analysis. $\mathrm{F1}@5^\circ$ evaluates the simultaneous correctness of localization, class, and tilt, and failure-penalized MAE90 aggregates angular errors and failure penalties over all ground-truth objects.
 \item \textbf{We propose CoLSI-Net for cooperative marker perception.} The network identifies marker classes and recovers the complete visible regions of marker boards, providing object support for RGB cropping and regional geometry extraction. Coupled with the downstream tilt module, it forms a complete pipeline from images to surface descriptions.
 \item \textbf{We introduce three complementary designs: CFA, QSF, and CCSA.} CFA establishes bidirectional shallow-to-deep correspondence and propagates consistency; QSF organizes dynamic cross-scale support; and CCSA couples the two modules through query context and candidate consistency priors. Together, they refine features for visible-region recovery.
 \item \textbf{We provide a quantitative full-pipeline baseline and experimental analysis of CoLSI-Net.} On the CoLSI dataset, foreground mIoU reaches 98.72\%, joint $\mathrm{F1}@5^\circ$ reaches 83.26\%, and MAE90 is $3.39^\circ$. Comparisons with 12 segmentation, 5 geometry, and 14 tilt-estimation methods, together with individual-module results and error decomposition, provide reference results for subsequent research.
\end{enumerate}
Section~\ref{sec:related} reviews related methods and datasets. Section~\ref{sec:data} presents the CoLSI task and dataset construction. Section~\ref{sec:baseline} describes the complete baseline. Section~\ref{sec:experiments} reports the evaluation and analysis, and Section~\ref{sec:conclusion} concludes the paper.

\section{Related work}\label{sec:related}

\subsection{Semantic segmentation and cross-scale feature modeling}
Semantic segmentation combines category context with spatial boundaries. FCN performs dense prediction through a fully convolutional architecture, while U-Net passes encoder details to the decoder through skip connections~\citep{long2015fcn,ronneberger2015unet}. PSPNet's pyramid pooling and DeepLabV3+'s atrous convolutions and decoding expand context and refine regions~\citep{zhao2017pspnet,chen2018deeplabv3plus}. SegFormer combines a hierarchical Transformer with lightweight decoding; Mask2Former uses masked attention between queries and image features~\citep{xie2021segformer,cheng2022mask2former}. SegNeXt extracts multiscale features with MSCAN and aggregates context with LightHam~\citep{guo2022segnext}, whose Hamburger module models global dependencies through matrix decomposition~\citep{geng2021hamburger}. Cooperative markers' contours, internal patterns, and occlusions require cross-layer fusion that preserves semantics and detail.

Cross-layer fusion requires spatial correspondence and support selection. SFNet aligns shallow and deep features through learned semantic flow~\citep{li2020sfnet}. Deformable DETR sparsely samples multiscale support to reduce dense global interactions~\citep{zhu2021deformabledetr}. Gated-SCNN gates shape and semantic branches to strengthen boundaries~\citep{takikawa2019gatedscnn}. SBEPNet uses semantic boundaries to enhance high-level features and guide long-range dependency modeling~\citep{chen2021sbepnet}. GMNet combines global information extraction, low-level semantic enhancement, and multiscale fusion for remote sensing segmentation~\citep{wang2024gmnet}. Video representations also learn correspondences through temporal cycle consistency~\citep{wang2019timecycle}. We study shallow-to-deep correspondence within one image using SegNeXt-B. CFA produces bidirectional context and consistency, QSF organizes dynamic cross-scale support, and CCSA aggregates support using correspondence context and candidate consistency. Together, they link spatial alignment to support weighting for complete visible-region recovery.

\subsection{Benchmarks for semantic segmentation and landing perception}
Cityscapes annotates street-scene semantics and instances, evaluating regions and objects with IoU, instance-size-weighted iIoU, and instance segmentation AP~\citep{cordts2016cityscapes}. ADE20K annotates objects, instances, and parts; SceneParse150 evaluates parsing over 150 semantic categories~\citep{zhou2019ade20k}. UAVid densely annotates eight classes in oblique urban videos, while the Semantic Drone Dataset provides pixel-level semantics for low-altitude urban scenes~\citep{lyu2020uavid,tugrazsemanticdrone}. WildUAV pairs RGB images with photogrammetric depth and camera poses, evaluating single-image scene geometry through depth errors and threshold accuracy~\citep{florea2021wilduav}.

Landing datasets target markers or supporting surfaces. ULMD provides designed markers in multiple poses for relative pose recognition with URA-YOLO~\citep{qiu2025ura}. VisLanding adds safe-region labels to WildUAV, maps Semantic Drone semantics to safe and unsafe regions, and evaluates landing-region recognition with pixel-level metrics~\citep{tan2025vislanding}. UAV-LID pairs surface boxes with tilt angles in synthetic and real images, evaluating detection mAP and accuracy within angular error thresholds~\citep{uavlid2026}. CoLSI links complete visible masks of multiclass markers to local planar support and gravity-referenced tilt. Its data support component comparisons; object matching jointly evaluates region, category, and tilt correctness alongside object-level failures.

\subsection{Landing-surface tilt perception and monocular geometry representations}
AprilTag and ArUco recover camera-relative pose from coded patterns and predefined corner relationships~\citep{wang2016apriltag2,garrido2014aruco}. Laser and camera measurements estimate relative orientation of designated landing surfaces; millimeter-wave ranging with known reflector arrangements recovers platform attitude~\citep{dougherty2014laser,iizuka2023inclination}. SafeUAV jointly estimates depth and landable regions. Monocular methods for unknown structured environments combine segmentation, depth, and slope for landing-region selection and relative pose estimation~\citep{marcu2018safeuav,zhang2025monocularlanding}. These approaches use marker geometry, active measurements, or scene representations. Surface measurement requires associating observations with a region and defining an orientation reference.

Metric3Dv2 handles camera-intrinsic differences through a canonical camera-space transformation and jointly predicts metric depth and normals~\citep{metric3dv2}. UniDepthV2 estimates metric three-dimensional structure using camera and pseudo-spherical representations~\citep{unidepthv2}. DSINE models local orientations through per-pixel rays and relative rotations between neighboring normals~\citep{dsine}. MoGe-3 represents an initial point map as a sparse voxel shell, refining geometry through log-depth residuals~\citep{moge3}. GeoCalib combines learning and geometric optimization to infer intrinsics and gravity from images~\citep{veicht2024geocalib}. A visible mask defines the geometric sampling region. Plane fitting or normal aggregation yields an orientation that, with gravity in the same coordinate frame, determines tilt relative to the horizontal plane.

ConvNeXt encodes perspective shape, texture, and edges in RGB images~\citep{liu2022convnext}. For cooperative markers with unknown instance-specific geometric templates, we compare RGB region regression and RGB--geometry fusion under the same object definition, connecting each segmentation frontend to a frozen tilt module. Predicted regions define appearance crops and geometric support. Complete-task evaluation links region recovery, category recognition, and tilt outputs to assess segmentation's effect on subsequent surface measurement.

\section{A benchmark for cooperative UAV landing perception and surface tilt estimation}\label{sec:data}
CoLSI describes each cooperative marker by category, visible extent, surface tilt, and slope level. This section defines its inputs, outputs, synthetic and real observations, annotations, and splits.

\subsection{Task definition and object-level outputs}
Given a single RGB image $I$, camera intrinsics $K$, and a reliable gravity direction $\mathbf g_C$ in the camera coordinate frame, the task produces an object-level description:
\begin{equation}
 F(I,K,\mathbf g_C)=\{(c_i,M_i,\widehat\alpha_i,s_i)\}_{i=1}^{N}.
 \label{eq:task}
\end{equation}
Here, $N$ is the number of predicted objects, $c_i$ is the marker category, $M_i$ is the complete visible mask, $\widehat\alpha_i$ is the predicted surface tilt relative to the horizontal plane, and $s_i$ is the tilt-based landing status. We define the three levels in Table~\ref{tab:landing-status} and assign them using the unrounded tilt. When tilt is missing or invalid, the category and mask are retained, while tilt and status are left empty. An empty set is returned when no object is predicted.

\begin{table}[pos=!h]
 \centering
 \caption{Mapping between surface tilt and tilt-based landing status.}
 \label{tab:landing-status}
 \colsiTableBody
 \begin{tabular*}{\linewidth}{@{\extracolsep{\fill}}lccc@{}}
 \toprule
 Landing status $s_i$ & Safe & Cautious & Unsafe \\
 \midrule
 Predicted tilt $\widehat\alpha_i$ & $[0^\circ,5^\circ]$ & $(5^\circ,15^\circ]$ & $(15^\circ,90^\circ]$ \\
 \bottomrule
 \end{tabular*}
\end{table}

The complete visible mask covers both the pattern and the base color of the target board, excluding occluded pixels. A separately stored local planar patch specifies the geometric support region. No-Landing denotes a prohibited-landing pattern; slope level describes surface tilt. Both are reported separately. Camera rotation changes a normal's coordinates, so the normal and gravity share a camera coordinate frame for tilt computation relative to the horizontal plane. Intrinsics and gravity are inference inputs; instance-specific geometric templates, ground-truth depth, normals, and tilt support data construction and evaluation. Section~\ref{sec:protocol} gives the scoring rules.

\subsection{Data acquisition, annotation, and quality control}
CoLSI comprises CoLSI-Sim, CoLSI-RealMarks, and CoLSI-RealCalib (Table~\ref{tab:dataset}), respectively providing semantic and geometric ground truth for training and quantitative evaluation, marker appearances under real backgrounds and imaging conditions, and camera-calibration and supporting-surface attitude references. The categories are Circle, Concentric, Crescent, H, No-Landing, T, and UAP, plus separately encoded background. Fig.~\ref{fig:dataset-qualification-placeholder} shows these seven classes, complete visible masks, separate local planar patches, and checkerboard calibration scenes.

\begin{colsiWideTable}
 \centering
 \caption{CoLSI subsets, image resolutions, and annotation information.}
 \label{tab:dataset}
 \colsiTableBody
 \begin{tabular*}{\linewidth}{@{\extracolsep{\fill}}lrc>{\raggedright\arraybackslash}p{.58\linewidth}@{}}
 \toprule
 Subset & Images & Resolution (px) & Annotations and reference data \\
 \midrule
 CoLSI-Sim & 15,400 & $640 \times 360$ & 	Simulated ground truth for segmentation, geometry and tilt. \\
 \addlinespace[2pt]
 CoLSI-RealMarks & 4,051 & $1920 \times 1080$ & 11 videos; manual masks for all seven classes. \\
 \addlinespace[2pt]
 CoLSI-RealCalib & 4,042 & $1920 \times 1080$ & 8 checkerboard videos with candidate intrinsics and reference tilts. \\
 \midrule
 Total & 23,493 & Two resolutions & 15,400 synthetic images and 8,093 real images. \\
 \bottomrule
 \end{tabular*}
\end{colsiWideTable}

CoLSI-Sim renders RGB images with Cycles in Blender 4.5.15 at 32 samples per pixel. Independently controlled surface and camera attitudes combine tilts from $0^\circ$ to $45^\circ$ with different viewpoints. RGB images, semantic labels, and geometric ground truth share one scene projection. Camera attitude transforms world-frame surface normals and the vertical direction into camera-frame normals and gravity. Annotations from the same scene categories and geometry include semantic labels, instance-visible regions, planar patches, intrinsics, gravity, depth, normals, and ground-truth tilt. Semantic PNGs encode background as 0 and foreground as 1 to 7; instance categories use 0 to 6 with an offset of 1 to match semantic labels. Checks of image--label correspondence, projection and ray geometry, valid regions, and category encoding ensure consistent object identities across pixel regions and geometric quantities.

CoLSI-RealMarks is drawn from 11 videos for real-image region-response analysis, with manually annotated complete visible masks for all seven classes. CoLSI-RealCalib contains eight videos of an A3 checkerboard captured with a DJI Mini 4K. Reference angles comprise inclinometer measurements of $22.5^\circ$ and $3.5^\circ$ and a recorded $0^\circ$ level-ground condition. Separate from the seven marker classes, the checkerboard supports camera-intrinsic and local surface-attitude analysis. Intrinsics use the standard camera calibration model~\citep{zhang2000calibration}. Candidate intrinsics, supporting-surface reference angles, and local paper-surface attitudes characterize geometric observations under paper curling and camera motion. Synthetic data support quantitative evaluation; real images support region-response and sampling analyses. Per-frame gravity, local planar ground truth, and independent tilt measurements are planned for real-image object-level evaluation.

\begin{colsiWideFigure}
 \centering
 \includegraphics[width=\paperfigurewidth]{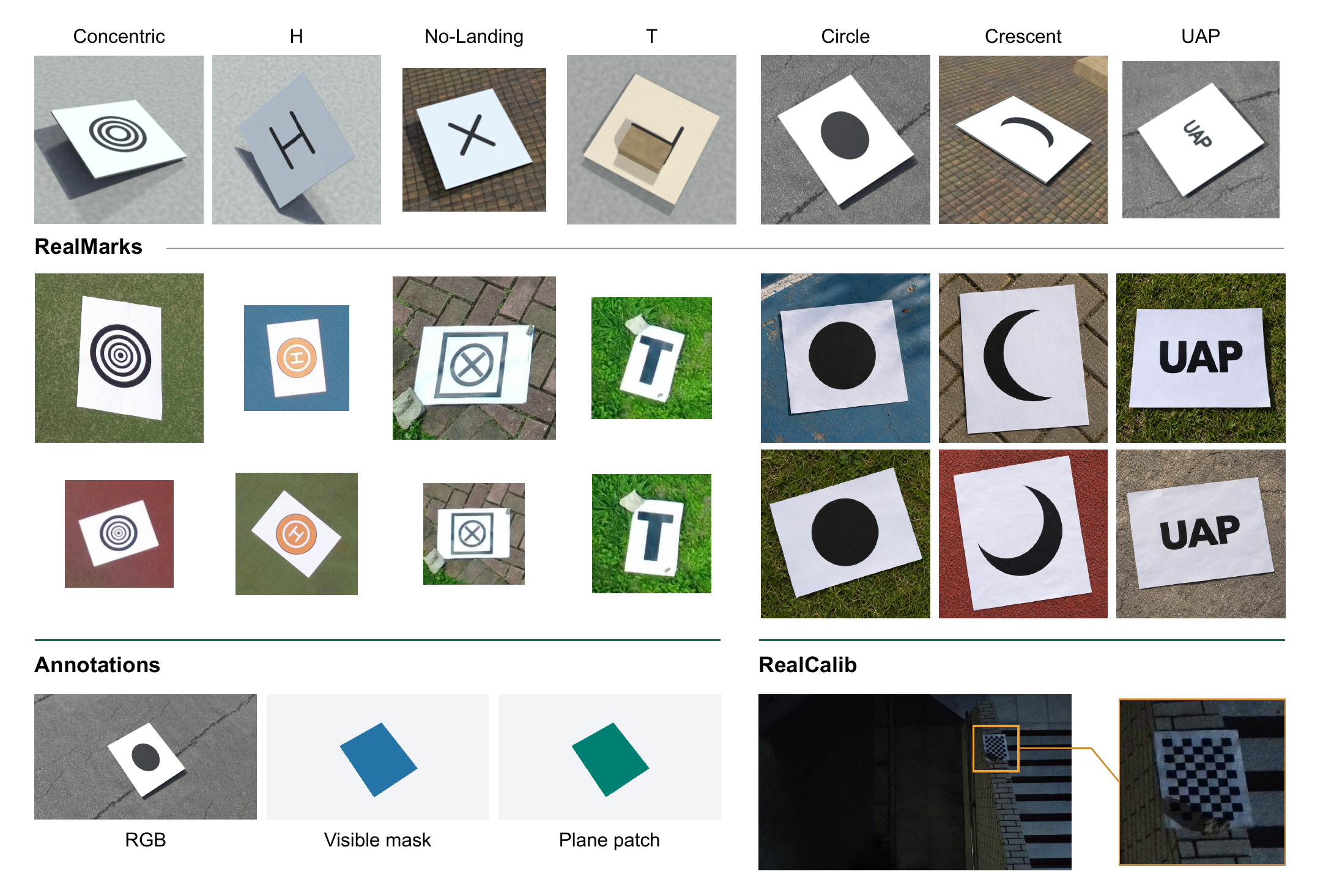}
 \caption{Marker appearance, region annotations, and calibration scenes in CoLSI. The seven marker classes are Circle, Concentric, Crescent, H, No-Landing, T, and UAP. The Annotations panel shows the RGB image, complete visible mask, and local planar patch; the RealCalib panel shows checkerboard calibration scenes.}
 \label{fig:dataset-qualification-placeholder}
\end{colsiWideFigure}

\subsection{Data splits and distribution statistics}
CoLSI contains 23,493 images: 15,400 synthetic and 8,093 real, including 4,051 real-marker and 4,042 calibration images. CoLSI-Sim provides 14,000 target-containing images, 1,400 entirely negative images, and 21,460 object observations. Training, validation, and test contain 10,780, 2,310, and 2,310 images, with 14,910, 3,220, and 3,330 object observations, respectively. Validation and test each include 210 entirely negative images. An object observation is the scoring unit; different viewpoints or scenes of the same physical object count separately. Splitting by template, physical object, and scene state yields zero exact glyph-hash duplicates between validation and test. The three splits share background categories, geometry generation rules, physically based rendering (PBR) material sources, and a single high-dynamic-range image (HDRI) environment, supporting comparisons across scenes from these appearance sources. Region and tilt models share the training, validation, and test splits. Entirely negative validation and test images measure target-free false positives. Fig.~\ref{fig:data-distributions} summarizes category, tilt, and visible-scale distributions. The seven classes have similar counts of 2,990 to 3,230 observations per class. Per-split empirical cumulative distributions of ground-truth tilt and visible-mask area relative to image area describe attitude coverage and image scale.

\begin{colsiWideFigure}
 \centering
 \includegraphics[width=\paperfigurewidth]{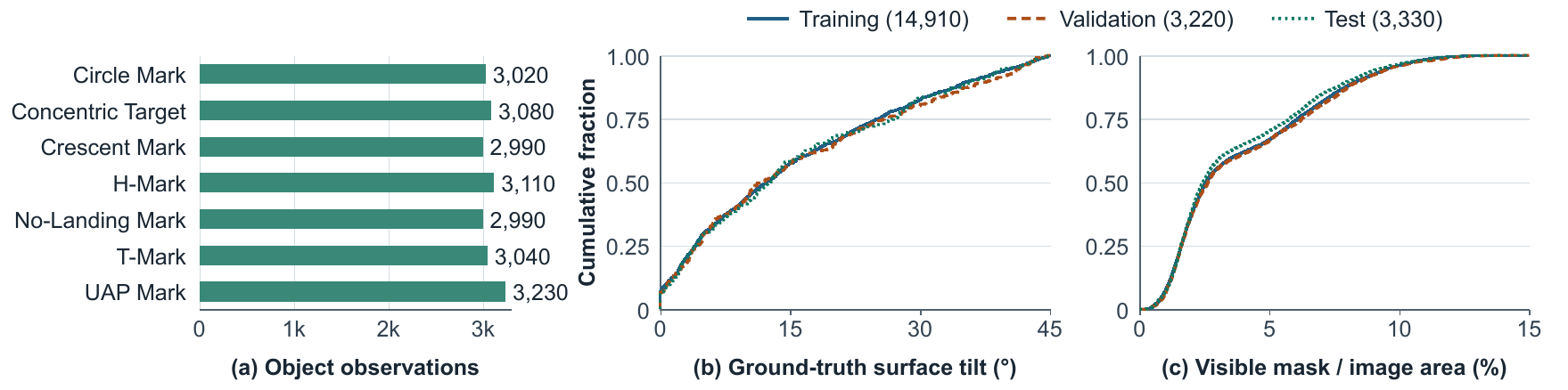}
 \caption{Distributions of object categories and geometric attributes in CoLSI. (a) Category counts for the 21,460 object observations across the three splits. (b) Empirical cumulative distributions of ground-truth surface tilt. (c) Empirical cumulative distributions of visible-mask area relative to image area, at an image resolution of $640\times360$. Curves correspond to the training, validation, and test sets; parenthesized values in the legend give the number of object observations.}
 \label{fig:data-distributions}
\end{colsiWideFigure}

\section{A baseline for surface tilt perception in cooperative UAV landing}\label{sec:baseline}

\subsection{Baseline pipeline}
\begin{figure*}[pos=!tb,abovecap=4pt,belowcap=4pt]
 \centering
 \includegraphics[width=\paperfigurewidth]{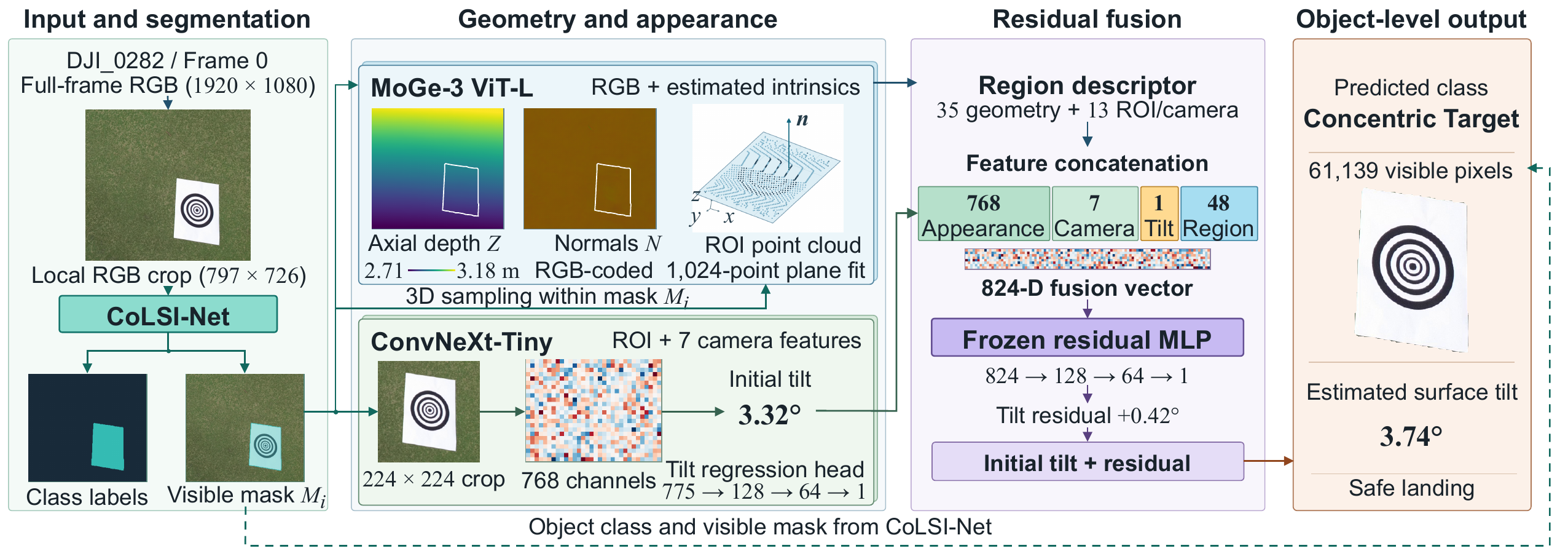}
 \caption{Pipeline from an RGB image to object-level landing perception. CoLSI-Net extracts marker classes and visible regions. MoGe-3 and ConvNeXt-Tiny extract regional geometry and appearance features, respectively, and the residual MLP refines the initial RGB tilt. The white contour defines the geometric sampling region. The concentric-circle marker has a final predicted tilt of $3.74^\circ$, corresponding to safe landing.}
 \label{fig:task-pipeline-placeholder}
\end{figure*}

The baseline implements Eq.~\eqref{eq:task} through segmentation, object features, and tilt fusion (Fig.~\ref{fig:task-pipeline-placeholder}). CoLSI-Net predicts marker classes and complete visible masks from RGB. ConvNeXt-Tiny estimates initial tilt from crops defined by mask bounding boxes; MoGe-3 ViT-L predicts full-frame depth and normals for sampling within masks. A residual MLP fuses appearance, camera information, and regional geometry to refine tilt and assign landing status (Table~\ref{tab:landing-status}).

Comparisons share frozen MoGe-3, ConvNeXt-Tiny, residual MLP, and training normalization statistics, re-extracting inputs from each frontend's objects. In Fig.~\ref{fig:task-pipeline-placeholder}, GeoCalib supplies original-frame intrinsics and gravity; plane-fitting and normal-aggregation features refine the RGB tilt from $3.32^\circ$ to $3.74^\circ$, corresponding to safe landing.

\subsection{CoLSI-Net}\label{sec:method}

\subsubsection{Overall architecture}
\begin{figure*}[pos=!tb,abovecap=4pt,belowcap=4pt]
 \centering
 \includegraphics[width=\textwidth]{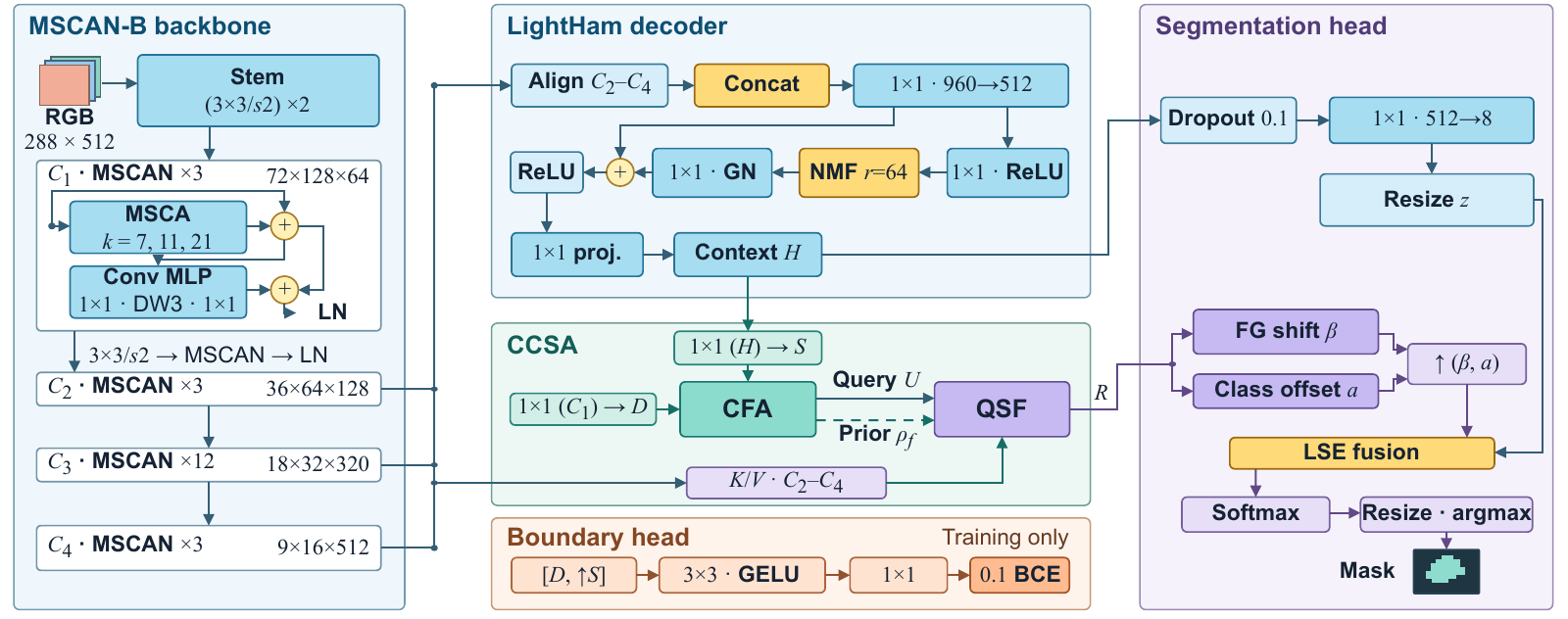}
 \caption{CoLSI-Net architecture. MSCAN-B and LightHam produce context $H$ and eight-class base logits $z$. CCSA passes the CFA query feature $U$ and forward consistency $\rho_f$ to QSF to obtain the refined feature $R$. The foreground shift $\beta$ and class offsets $a$ are fused with $z$ using LSE compensation to produce the semantic mask. The boundary head provides auxiliary supervision during training.}
 \label{fig:architecture}
\end{figure*}

CoLSI-Net combines MSCAN-B, LightHam, CFA--QSF refinement, and shared heads (Fig.~\ref{fig:architecture}), retaining the SegNeXt-B encoder and decoder~\citep{guo2022segnext,geng2021hamburger}. Its four stages have 3, 3, 12, and 3 blocks. Multiscale convolutional attention and convolutional MLPs produce $C_1,C_2,C_3,C_4$ with 64, 128, 320, and 512 channels. LightHam bilinearly resamples $C_2$ through $C_4$ to $C_2$ resolution, concatenating 960 channels and reducing them to 512 through $1\times1$ convolution. Hamburger aggregation and projection yield $H$, and classification yields logits $z$ for background and seven marker classes. CFA aligns $C_1$ with $H$ into a query for QSF's deeper-scale sampling; CCSA weights candidates by consistency. Shared feature $R$ feeds foreground and class heads to refine logits and recover complete visible regions (Table~\ref{tab:baseline-method-changes}).

\begin{table*}[pos=tb]
 \centering
 \caption{Feature processing, semantic readout, and training supervision in SegNeXt-B and CoLSI-Net.}
 \label{tab:baseline-method-changes}
 \colsiTableBody
 \begin{tabular*}{\linewidth}{@{\extracolsep{\fill}}>{\raggedright\arraybackslash}p{.18\linewidth}>{\raggedright\arraybackslash}p{.25\linewidth}>{\raggedright\arraybackslash}p{.52\linewidth}@{}}
 \toprule
 Component & SegNeXt-B & CoLSI-Net \\
 \midrule
 Feature alignment & Fixed-grid interpolation aligns $C_2$--$C_4$. & CFA aligns $C_1$ and the deep context in both directions and weights feature transfer by cycle consistency. \\
 \addlinespace[2pt]
 Cross-scale support & LightHam aggregates the aligned features. & QSF samples at three native scales. CCSA uses CFA consistency to adjust external candidate weights and retains a self candidate. \\
 \addlinespace[2pt]
 Semantic readout & Base logits $z$ for eight classes. & Shared features $R$ yield a foreground shift $\beta$ and seven class offsets $a$ for LSE-compensated fusion with $z$. \\
 \addlinespace[2pt]
 Training loss & Semantic cross-entropy. & Semantic cross-entropy plus an auxiliary boundary loss. \\
 \bottomrule
 \end{tabular*}
\end{table*}

\subsubsection{CFA: bidirectional feature alignment}
CFA aligns shallow detail and deep context (Fig.~\ref{fig:cfa-qsf}(a)). Two $1\times1$ projections map $C_1$ and $H$ to 128-channel $D$ and $S$. Forward alignment concatenates upsampled $S$ with $D$. A $3\times3$ convolution, GELU, and $3\times3$ convolution map 256 input channels through 64 hidden channels to 2-channel displacement; reverse alignment identically processes downsampled $D$ and $S$. Tanh with scaling by 4 bounds displacement to $\pm4$ $C_1$ pixels per axis. Bilinear sampling transfers features between grids. These bidirectional paths extend learned spatial alignment~\citep{li2020sfnet} with correspondence-consistency assessment.

Sampling reverse displacement at forward positions and vice versa gives round-trip deviations. Smoothed distance and exponential decay yield $\rho_f$ and $\rho_b$, with smoothing $10^{-3}$ and decay scale 2. Failed first-step, return-endpoint, or correspondence-validity checks set weights to zero. Weighted transfers are resampled to shallow resolution and averaged as $T$. Concatenating $T$ and $D$, followed by $1\times1$ convolution and GELU, yields 128-channel $U$; $\rho_f$ enters CCSA. Concatenated $D$ preserves shallow detail, so queries still use $D$ when both path weights vanish. Sampling uses pixel centers, border extension, and \texttt{align\_corners=False}. Consistency weights stop gradients; differentiable feature sampling provides semantic supervision to displacement branches.

\subsubsection{QSF: cross-scale candidate sampling}
\begin{figure*}[pos=!tb,abovecap=4pt,belowcap=4pt]
 \centering
 \includegraphics[width=\textwidth]{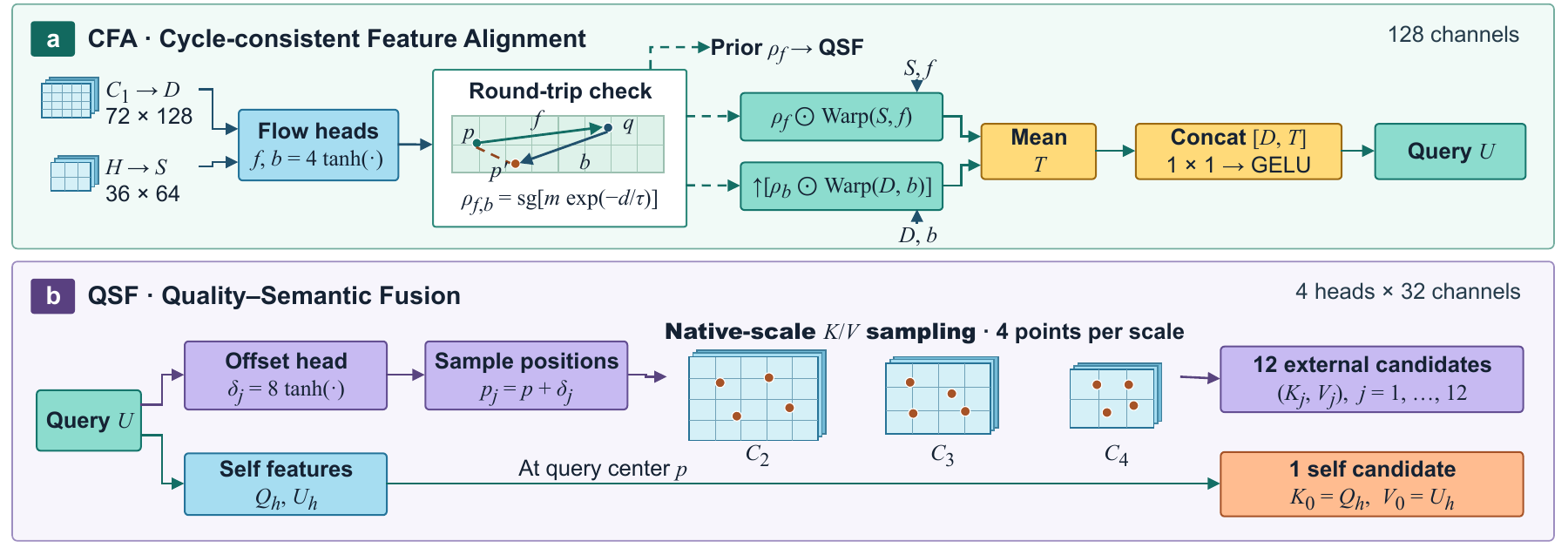}
 \caption{Feature transfer and candidate sampling in CFA and QSF. (a) CFA measures round-trip consistency along $p\!\to\!q\!\to\!p'$ and combines the bidirectionally transferred features with consistency weights to form query $U$. (b) QSF predicts sampling offsets from $U$. Each attention head samples 4 key--value pairs at the native resolution of each of $C_2$, $C_3$, and $C_4$, and adds 1 self candidate. Dots denote external sampling positions. Figure~\ref{fig:ccsa-coupling} details the weighting of the 12 external candidates and the self candidate.}
 \label{fig:cfa-qsf}
\end{figure*}

QSF predicts queries and sampling positions (Fig.~\ref{fig:cfa-qsf}(b)). Projecting $U$ through $1\times1$ convolution gives 128 channels for 4 heads of 32 dimensions. Another $1\times1$ convolution predicts 96 channels of two-dimensional offsets: 4 positions per scale $C_2,C_3,C_4$, totaling 12 external candidates per head. Tanh scaled by 8 limits offsets to $\pm8$ $C_1$ pixels per axis. Offsets plus query positions give coordinates checked independently by each head. If all 12 candidates are out of bounds, the first $C_2$ candidate moves to the query center before feature and consistency sampling.

Per-scale $1\times1$ projections produce 256 channels: 128-channel keys and 128-channel values. Bilinear sampling on native grids supplies keys and values; query--key similarity gives content scores for weighted summation. Multiscale sparse sampling~\citep{zhu2021deformabledetr} gives each query's 4 heads 48 external positions plus a head-partitioned self candidate; CCSA jointly weights them.

\subsubsection{CCSA: consistency-guided candidate fusion}
\begin{figure*}[pos=!tb,abovecap=4pt,belowcap=4pt]
 \centering
 \includegraphics[width=\textwidth]{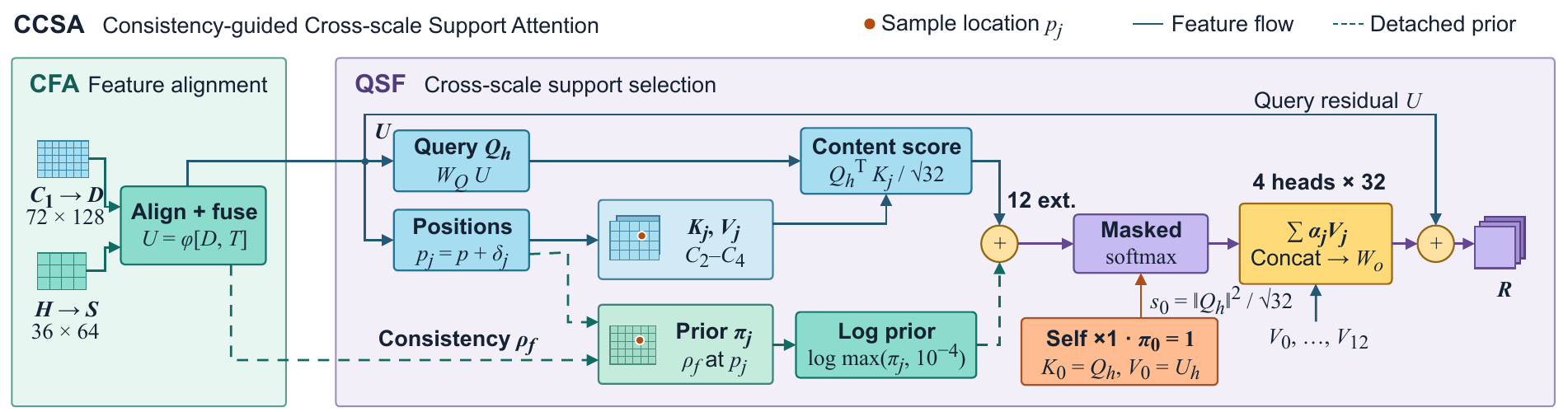}
 \caption{Consistency priors and cross-scale support aggregation in CCSA. Each attention head samples $\rho_f$ at the 12 external candidate positions and adds the logarithmic priors to the content scores. Valid external candidates are normalized together with a self candidate whose prior is 1. The four head outputs are concatenated and projected, then combined with the query through a residual connection to obtain $R$. Solid lines indicate feature flow, and dashed lines indicate the prior paths with stopped gradients.}
 \label{fig:ccsa-coupling}
\end{figure*}

CCSA couples CFA and QSF (Fig.~\ref{fig:ccsa-coupling}): $U$ drives QSF query and position prediction; $\rho_f$ sampled at external positions supplies priors $\pi_j$ from one shallow-grid map across all three scales. Query--key scores divided by $\sqrt{32}$ receive log-consistency priors before softmax. Each head's self candidate uses the projected query as key and a 32-dimensional $U$ portion as value, with prior 1. The 12 external and 1 self candidates normalize jointly, masking out-of-bounds entries:
\begin{equation}
 w_j=\operatorname{softmax}_j\!\left(
 \frac{Q^{\mathsf T}K_j}{\sqrt{32}}+\log\max(\pi_j,10^{-4})\right).
 \label{eq:attention}
\end{equation}
Here, $Q$ is the head's query, $K_j$ a candidate key, and $w_j$ its normalized weight. Softmax covers valid external and self candidates; greater consistency increases weight at equal content scores. Four head-wise weighted sums concatenate into 128 channels, undergo $1\times1$ projection, and add to $U$ to yield $R$. Consistency maps and prior-sampling coordinates stop gradients; key--value sampling retains coordinate gradients for semantic supervision of position prediction. Standalone QSF queries use fixed upsampled context; CoLSI-Net combines CFA-transferred $T$ for queries with candidate consistency priors.

\subsubsection{Shared prediction heads and training}
Shared $R$ feeds parallel $1\times1$ heads for 1-channel foreground shift $\beta$ and 7-channel class offsets $a$. Head outputs and $z$ return to input resolution. Offsets modify seven foreground channels; their aggregate logsumexp change is subtracted uniformly before adding $\beta$ to these seven channels. Background stays fixed, separating class redistribution from collective foreground scoring up to mixed-precision approximation. Softmax and argmax give eight-class probabilities and predictions. At native resolution, assigned pixels require finite foreground probability at least 0.5; 8-connected components require at least 100 pixels. Their classes and complete visible masks enter tilt estimation; all retained objects, including low-confidence and invalid-tilt outputs, enter scoring.

Semantic cross-entropy jointly supervises the main and refinement branches; boundary binary cross-entropy has weight 0.1. The boundary head concatenates $D$ and upsampled $S$: $3\times3$ convolution, GELU, and $1\times1$ convolution map 256 channels through 32 hidden channels to 1 output. Four-neighborhood class changes define boundaries; losses exclude label 255 and letterbox padding. Shared heads predict classes and masks at inference. Zero-initialized final layers of the CFA displacement predictors and foreground/class heads preserve initial main-branch outputs. QSF position weights start at zero; biases place four axial candidates 4 $C_1$ pixels from center. Other projection, attention, and boundary convolutions use PyTorch defaults. Section~\ref{sec:experiments} specifies optimization and budgets.

\subsection{Tilt estimation with RGB--geometry fusion}\label{sec:geometry}
\begin{figure*}[pos=!tb,abovecap=4pt,belowcap=4pt]
 \centering
 \includegraphics[width=0.94\textwidth]{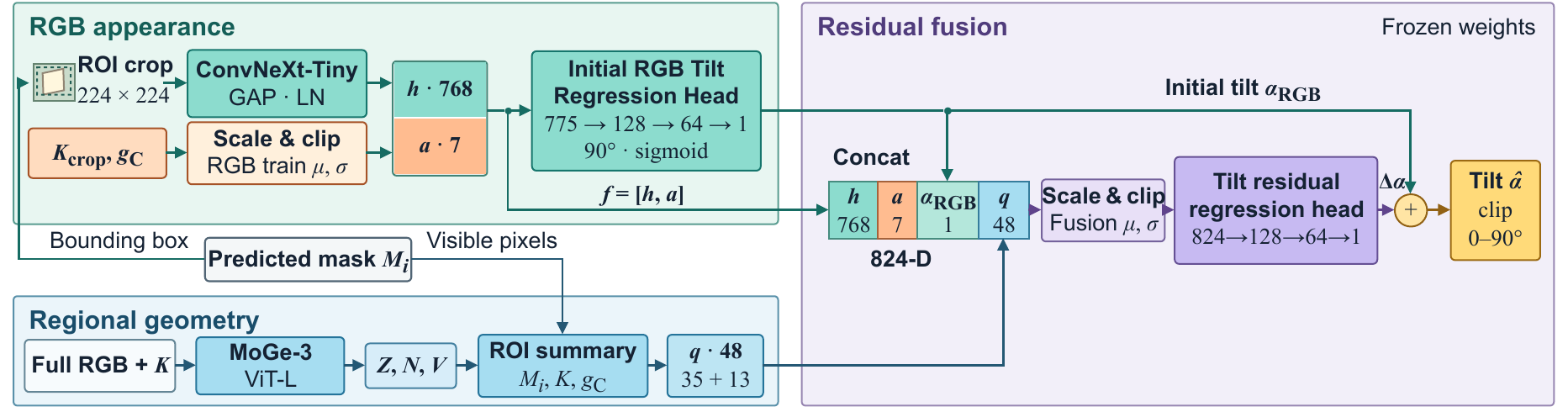}
 \caption{Tilt estimation through RGB appearance and regional geometry fusion. The bounding box of the predicted mask $M_i$ defines the RGB crop, and visible pixels provide geometric samples. The 768-dimensional appearance feature, 7 camera auxiliaries, initial RGB tilt, and 48-dimensional regional summary form an 824-dimensional vector. The frozen MLP predicts a residual that is added to the initial tilt. The output is clipped to $[0^\circ,90^\circ]$ and used to assign the landing status.}
 \label{fig:fixed-angle-fusion-placeholder}
\end{figure*}

Tilt estimation fuses masked depth, normals, and observation conditions with initial regression from RGB crops and camera information through a residual MLP (Fig.~\ref{fig:fixed-angle-fusion-placeholder}). Features have fixed length; weights and training statistics stay frozen for predicted-object inputs.

\subsubsection{Regional geometry encoding}
MoGe-3 predicts axial depth and normals from RGB and horizontal field of view, derived using equal focal lengths and a centered principal point. Sampling checks depth and normal validity separately at up to 1024 regularly spaced raster-order positions within mask $M_i$. Intrinsics back-project valid depths for unit-weight total least-squares (TLS) plane fitting; second moments aggregate valid unit normals despite opposite orientations. Each branch requires at least 32 valid samples, checking point-set degeneracy or normal spectral gap. Camera-frame orientation and gravity give tilt through atan2 of cross-product magnitude and absolute dot product, converted to degrees, invariant to normal direction.

A 35-dimensional summary contains depth distribution, plane orientation and residuals, normal concentration, orientation agreement, and validity. Adding 13 dimensions for ROI extent, original-frame intrinsics, and gravity yields 48-dimensional $q$. Failed fields use zeros with validity indicators, retaining the object for fusion of orientation, regional support, and original-frame camera conditions.

\subsubsection{Initial RGB regression and residual fusion}
Square crops around $M_i$ bounding boxes add margin 0.15 per side relative to the longer dimension, fill out-of-frame pixels with RGB 114, and resize bilinearly to $224\times224$. Intrinsics follow cropping, translation, and resizing; gravity retains original camera coordinates. Global average pooling and layer normalization of ConvNeXt-Tiny features yield 768 appearance dimensions. Normalized focal lengths and principal point after cropping, plus unit gravity, give 7 camera auxiliaries, standardized with RGB training statistics and clipped to $[-10,10]$. Concatenated features enter a 775--128--64--1 head with hidden ReLUs; sigmoid scaled by 90 gives initial tilt.

Fusion concatenates 768 appearance dimensions, 7 standardized camera auxiliaries, 1-dimensional initial tilt, and 48 regional dimensions into 824 inputs, each standardized with fusion-training mean and standard deviation and clipped to $[-10,10]$. Layers 824--128, 128--64, and 64--1, with hidden ReLUs, predict a 1-dimensional residual, added to RGB tilt before clipping to $[0^\circ,90^\circ]$. Training fits RGB on ground-truth ROIs, then freezes RGB and MoGe features to fit the residual MLP on the same objects and angle labels. Both stages use scaled-angle Smooth L1 and training-only normalization; all frontends share frozen models and statistics. Unrounded tilt assigns Table~\ref{tab:landing-status} categories. Invalid angles retain class and mask and leave tilt and status empty. Mask changes update geometry; box changes also update crops and camera auxiliaries, affecting both tilt inputs.

\section{Evaluation and analysis}\label{sec:experiments}
We report settings, metrics, and full-task, segmentation, geometry, and given-ROI tilt comparisons. CFA and QSF ablations assess region recovery, cost, and internal responses.

\subsection{Experimental settings and evaluation metrics}\label{sec:protocol}\label{sec:joint-metrics}\label{sec:mae90}
Fixed CoLSI-Sim splits (Section~\ref{sec:data}) contain 10,780 training, 2,310 validation, and 2,310 test images; validation and test contain 3,220 and 3,330 objects, respectively, and 210 fully negative images each. Predicted classes and complete visible masks evaluate joint segmentation, recognition, and tilt; ground-truth regions evaluate given-ROI tilt. CoLSI-RealMarks supports real-image spatial-response and support-allocation observations; CoLSI-RealCalib supports calibration and conditional surface-orientation observations. Simulation splits share material and appearance sources. The test split, used during earlier exploration, reports selected models. Let $G_f$ and $P_f$ be ground-truth and predicted objects in frame $f$. \textsc{MatchMasks} computes native-grid mask IoU and one-to-one Hungarian matches at $\mathrm{IoU}\geq0.50$, prioritizing match count, total IoU, then fixed-order ties. Angular thresholds share matches. All submitted objects, including low-confidence and invalid-tilt predictions, are scored; negative-image predictions are false positives.

Joint F1 requires simultaneous region, class, and tilt agreement. $\mathcal C_f$ contains spatial matches with correct classes and valid tilts. Validity requires a true estimation-success flag and a present, finite value in $[0^\circ,90^\circ]$. For match $(i,j)$, ground-truth tilt $\alpha_{fi}$ and prediction $\widehat\alpha_{fj}$ give absolute error $e_{fij}=|\widehat\alpha_{fj}-\alpha_{fi}|$. Joint F1 uses five tolerances, $1^\circ,2^\circ,3^\circ,5^\circ,10^\circ$. At threshold $\tau$, $TP_\tau$ counts matches in $\mathcal C_f$ across frames with errors at most $\tau$. Split-level ground-truth and prediction totals are $N_G$ and $N_P$; remaining objects contribute to $FN_\tau$ and $FP_\tau$, respectively:
\begin{equation}
 \mathrm{F1}@\tau=\frac{2TP_\tau}{2TP_\tau+FP_\tau+FN_\tau}
       =\frac{2TP_\tau}{N_G+N_P}.
 \label{eq:jointf1}
\end{equation}
Equation~\eqref{eq:jointf1} micro-aggregates objects. Wrong classes, invalid tilts, and excessive errors contribute FP and FN; misses contribute FN; extra or duplicate predictions contribute FP. Counts measure coverage, false positives, and tilt accuracy. Error tolerance $\tau$ differs from Table~\ref{tab:landing-status}'s slope thresholds on predicted tilt $\widehat\alpha_i$.

MAE90 uses all ground-truth objects as its denominator. For each object, $\widetilde e_{fi}$ is the angular error of a correctly classified valid match, or $90^\circ$ for a missed object, wrong class, or invalid tilt. Defining $N_{\mathrm{fail}}=N_G-\sum_f|\mathcal C_f|$ gives
\begin{align}
 \operatorname{MAE90}
 &=\frac{1}{N_G}\sum_f\sum_{i\in G_f}\widetilde e_{fi}\nonumber\\
 &=\frac{\sum_f\sum_{(i,j)\in\mathcal C_f}e_{fij}
              +90^\circ N_{\mathrm{fail}}}{N_G}.
 \label{eq:mae90}
\end{align}
MAE90 assigns one error in degrees per object. Missing, NaN/Inf, out-of-range, and explicitly invalid predictions enter $N_P$. Valid-match errors are independent of $\tau$: a correct-class valid match with $8^\circ$ error contributes FP and FN to $\mathrm{F1}@5^\circ$ and $8^\circ$ to MAE90. Unmatched predictions add FP to joint F1; MAE90 aggregates ground-truth errors and failures. Conditional MAE uses correctly classified valid matches.
Empty predictions give each ground-truth object FN and $90^\circ$ error; negative-image predictions give FP; two empty sets add zero to the joint F1 numerator and denominator. Split-level Recall and MAE90 are undefined at $N_G=0$, Precision at $N_P=0$, and joint F1 at $N_G+N_P=0$; cells remain empty (Algorithm~\ref{alg:joint-scoring}).

\begin{figure}[pos=tb]
\centering
 \begin{minipage}{\columnwidth}
  \normalfont\small\raggedright
  \refstepcounter{algorithm}\label{alg:joint-scoring}
  \hrule height 0.8pt
  \vspace{2.5pt}
  {\normalsize\textbf{Algorithm \thealgorithm:} Joint F1 and failure-penalized MAE90\par}
  \vspace{2.5pt}\hrule height 0.5pt
  \algrenewcommand{\algorithmicindent}{1.2em}
  \begin{algorithmic}
   \State \textbf{Input:} Ground truth $G_f$ and predictions $P_f$ per frame.
   \State \textbf{Output:} Split-level $\mathrm{F1}@\tau$ and $\mathrm{MAE90}$ (degrees).
   \smallskip
   \State \textbf{Begin}
   \State $T\gets\{1^\circ,2^\circ,3^\circ,5^\circ,10^\circ\}$
   \State $N_G,N_P,E\gets0$ and $\mathrm{TP}_\tau\gets0$ for each $\tau\in T$
   \For{each frame $f$}
    \State $N_G\gets N_G+|G_f|$,\quad $N_P\gets N_P+|P_f|$
    \State $A\gets\Call{MatchMasks}{G_f,P_f;\ \mathrm{IoU}\geq 0.50}$
    \For{each $g\in G_f$}
     \State $p\gets A(g)$ \hfill\textit{($\varnothing$ if unmatched)}
     \If{$p=\varnothing$ \textbf{or} $c_p\ne c_g$ \textbf{or} tilt is invalid}
      \State $E\gets E+90^\circ$,\quad \textbf{continue}
     \EndIf
     \State $e\gets|\widehat\alpha_p-\alpha_g|$,\quad $E\gets E+e$
     \For{each $\tau\in T$ such that $e\leq\tau$}
      \State $\mathrm{TP}_\tau\gets\mathrm{TP}_\tau+1$
     \EndFor
    \EndFor
   \EndFor
   \State $\mathrm{FP}_\tau\gets N_P-\mathrm{TP}_\tau$,\quad $\mathrm{FN}_\tau\gets N_G-\mathrm{TP}_\tau$ \quad$(\tau\in T)$
   \State $\mathrm{F1}@\tau\gets 2\,\mathrm{TP}_\tau/(N_G+N_P)$ \quad$(\tau\in T)$
   \State \Return $\{\mathrm{F1}@\tau\}_{\tau\in T}$ and $\mathrm{MAE90}=E/N_G$
   \State \textbf{End}
  \end{algorithmic}
  \vspace{2.5pt}\hrule height 0.5pt
 \end{minipage}
\end{figure}

Native-resolution confusion counts yield seven-class foreground mIoU, separate background IoU, foreground-macro Dice, Precision, and Recall, and boundary F1 with 2-pixel tolerance. Geometry evaluation includes every valid simulated surface, including background: depth AbsRel, RMSE, $\delta_1$, and coverage. $\delta_1$ is the proportion of valid pixels with relative depth ratio below 1.25. Predicted and ground-truth unit normals $\mathbf n$ and $\mathbf n^*$ yield angular error $\arccos(|\mathbf n^\mathsf T\mathbf n^*|)$ in degrees; normal MAE90 assigns 90 degrees to invalid outputs. Given-ROI tilt MAE90 and success within $5^\circ$ use all split ground-truth objects as the denominator. Pairs denote (val, test); bold values mark caption-scoped best accuracy, bold names identify selected base models.

Experiments use seed 17 and one run per configuration. The initial 30-epoch comparisons include the 12 segmentation methods and the independent SegNeXt-B, SegNeXt-B + QSF, SegNeXt-B + CFA, and CoLSI-Net configurations. At the end of this budget, CoLSI-Net achieves the best validation performance and continues to improve, motivating a longer training run. A separate final run spans 90 epochs; the highest full-validation foreground mIoU selects epoch 65, with earlier-epoch tie-breaking.
Final CoLSI-Net initializes from official pretrained MSCAN-B, with fresh modules, optimizer, and scheduler. Each epoch traverses the full training set at 288$\times$512, physical batch 24 and effective batch 48. AdamW uses base rate $6\times10^{-4}$, one-tenth backbone rate, weight decay 0.01, and gradient-norm limit 1. For epoch $e$, initial rate $\eta_0$, and rate $\eta(e)$ at epoch $e$, one cosine schedule spans training:
\begin{equation}
 \eta(e)/\eta_0=0.1+0.45\{1+\cos(\pi e/90)\},\quad0\leq e\leq90,
\end{equation}
The loss combines semantic cross-entropy with 0.1 times boundary BCE. Method-comparison SegNeXt-B uses semantic cross-entropy, physical batch 48; independent-module SegNeXt-B uses physical batch 24 and effective batch 48. Training uses CUDA/BF16 on RTX 5090 with TF32 disabled; validation fixes order, batch 8, and NMF seed 61107.

Both tilt stages use 14,910 training ground-truth ROIs. ConvNeXt-Tiny uses official ImageNet-1k initialization, 30 epochs, batch 210, and final-epoch weights. AdamW uses backbone and head rates $10^{-4}$ and $10^{-3}$, weight decay 0.01, and cosine decay to 0.1 of initial rates. Frozen RGB and MoGe-3 features train the 824-dimensional residual MLP: epoch 200 weights, batch 1024, constant AdamW rate $10^{-3}$, weight decay $10^{-4}$. Both stages divide predicted and true angles by 10 before SmoothL1, with $\beta=0.5$, gradient-norm limit 5, FP32, TF32 disabled, and training-derived normalization.
Full-task evaluation freezes MoGe-3, ConvNeXt-Tiny RGB, and residual MLP. New segmentation masks define geometric summaries; bounding boxes recompute RGB crops, intrinsics, and appearance features. The same-ROI RGB control shares crops, intrinsics, and gravity. Internal responses use one frozen-model forward pass on a single RGB image with BF16 and NMF seed 61107. Separate segmentation-cost measurements use RTX 5090, $288\times512$, batch 1, 20 warm-up passes, and 100 distinct images timed individually with synchronization. Mean GPU forward latency includes output interpolation; memory denotes peak GPU allocation.

\renewcommand{\dblfloatpagefraction}{.9}
\renewcommand{\floatpagefraction}{.9}
\renewcommand{\dbltopfraction}{.9}
\renewcommand{\topfraction}{.9}
\renewcommand{\bottomfraction}{.9}
\renewcommand{\textfraction}{.1}

\subsection{Comparative experiments and results}\label{sec:comparison}
\begin{figure*}[pos=!tb,abovecap=4pt,belowcap=4pt]
 \centering
 \includegraphics[width=\paperfigurewidth]{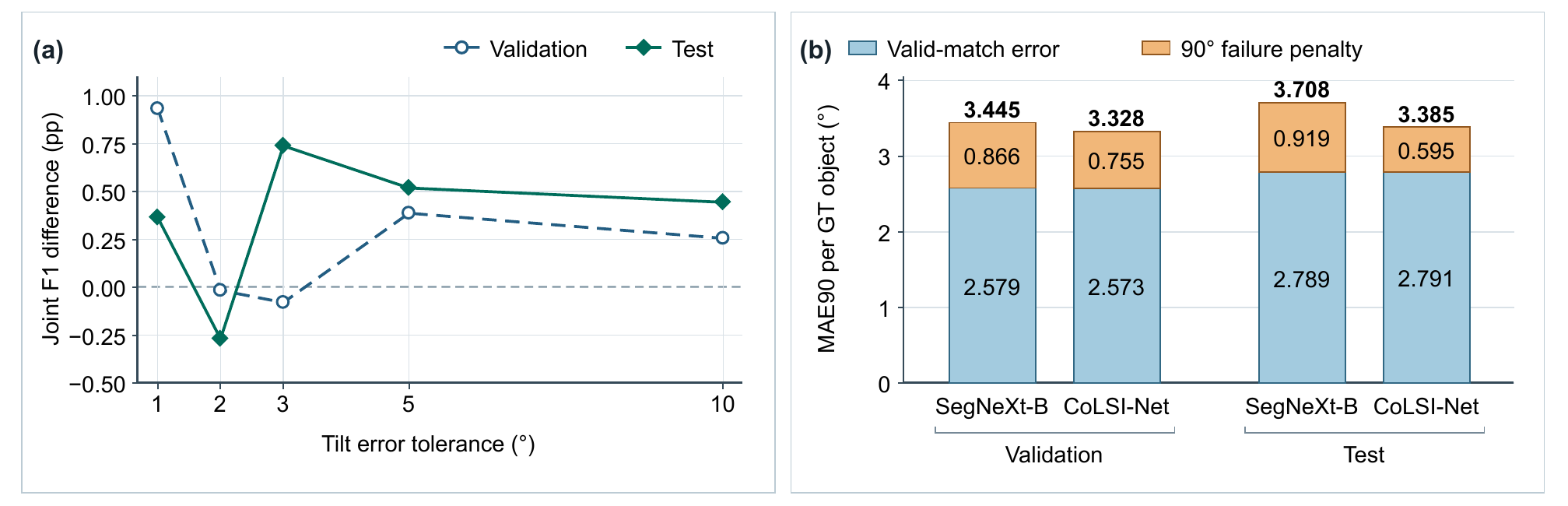}
 \caption{Full-task performance differences and error components for CoLSI-Net relative to SegNeXt-B. (a) Joint F1 differences at five angular error tolerances, computed as CoLSI-Net minus SegNeXt-B from the method comparison, in percentage points. (b) Stacked decomposition of MAE90. Blue denotes the sum of errors over correctly classified, valid-tilt matches divided by the total ground-truth count $N_G$; orange denotes the failure penalty $90^\circ N_{\mathrm{fail}}/N_G$. The bar height is their sum. Each pipeline's error components are calculated from its own prediction matches.}
 \label{fig:standard-chain-decomposition}
\end{figure*}

The full pipeline's test joint $\mathrm{F1}@5^\circ$ is 83.26\% and MAE90 $3.385^\circ$, the highest test joint F1 and lowest test MAE90 in Table~\ref{tab:full-standard}. Against SegNeXt-B fusion, joint F1 improves by 0.39 and 0.52 percentage points on validation and test; MAE90 decreases by 3.42\% and 8.69\%.
Lower full-task error mainly accompanies fewer recognition failures: SegNeXt-B and CoLSI-Net fusion miss 10 and 5 test objects and misclassify 24 and 17, reducing failures from 34 to 22. MAE90 failure penalties decrease $0.919^\circ$ to $0.595^\circ$; conditional MAE on each pipeline's correct-class valid matches remains $2.817379^\circ$ and $2.809442^\circ$, respectively (Fig.~\ref{fig:standard-chain-decomposition}(b)).

\begin{table*}[pos=tb]
 \centering
 \caption{Segmentation accuracy and full-task performance on predicted ROIs. Three segmentation front ends share the frozen MoGe-3, ConvNeXt-Tiny, and MLP fusion pipeline. SegNeXt-B also includes the RGB tilt head evaluated on the same predicted regions. Parentheses report validation and test metrics, respectively; bold values indicate the best result in each column for each split.}
 \label{tab:full-standard}
 \colsiTableBody
 \begin{tabular*}{\linewidth}{@{\extracolsep{\fill}}llrrr@{}}
 \toprule
 \multirow{2}{*}{Segmentation model} & \multirow{2}{*}{Tilt branch} & \multicolumn{3}{c}{Results (val, test)} \\
 \cmidrule(l){3-5}
  &  & Foreground mIoU (\%) $\uparrow$ & $\mathrm{F1}@5^\circ$ (\%) $\uparrow$ & MAE90 ($^\circ$) $\downarrow$ \\
 \midrule
 \multirow{2}{*}{SegNeXt-B} & RGB & \multirow{2}{*}{(98.221, 97.914)} & (\textbf{85.122}, 82.774) & (3.406, 3.675) \\
  & RGB + geometry &  & (84.440, 82.744) & (3.445, 3.708) \\
 \addlinespace[2pt]
 Mask2Former-Swin-Small & RGB + geometry & (98.085, 97.917) & (84.766, 82.452) & (3.662, 3.861) \\
 \midrule
 CoLSI-Net & RGB + geometry & (\textbf{98.686}, \textbf{98.719}) & (84.828, \textbf{83.263}) & (\textbf{3.328}, \textbf{3.385}) \\
 \bottomrule
 \end{tabular*}
\end{table*}

\begin{figure*}[pos=!tb,abovecap=4pt,belowcap=4pt]
 \centering
 \includegraphics[width=\paperfigurewidth]{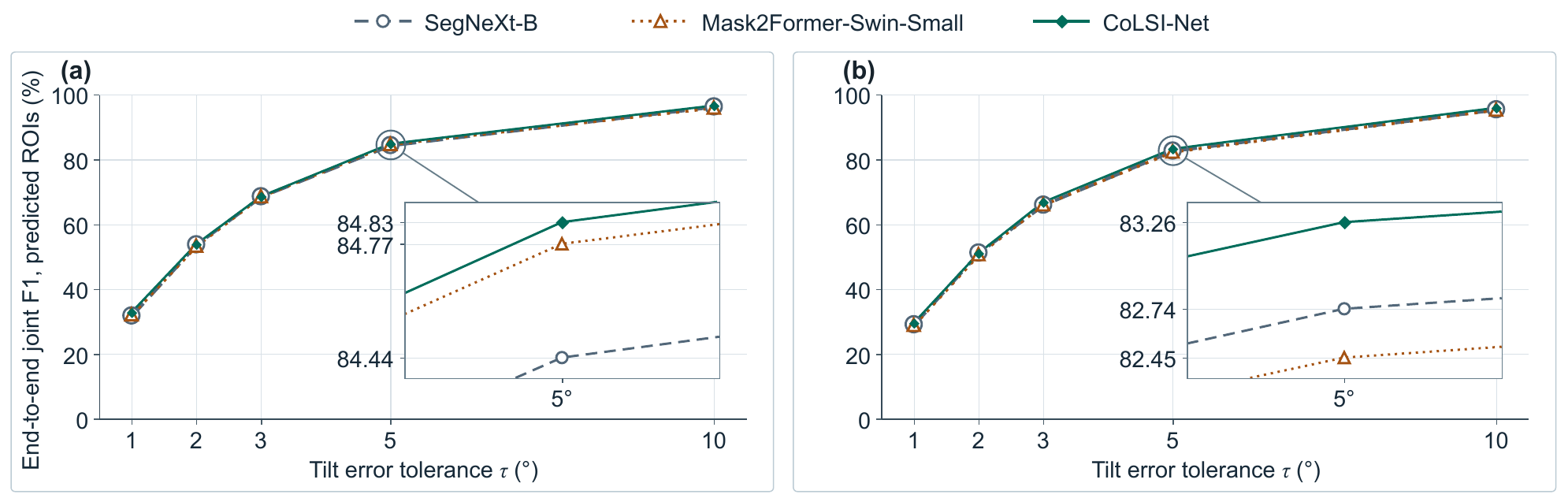}
 \caption{Full-task joint F1 versus angular error tolerance on (a) validation and (b) test. The three curves correspond to SegNeXt-B, Mask2Former-Swin-Small, and CoLSI-Net connected to the same frozen tilt module. Markers show measured values at tolerances of $1^\circ$, $2^\circ$, $3^\circ$, $5^\circ$, and $10^\circ$, with straight lines joining adjacent points. Insets enlarge the results at $5^\circ$ for each split; numerical values are given in Table~\ref{tab:full-standard}.}
 \label{fig:fulltask-thresholds}
\end{figure*}

On fixed SegNeXt-B ROIs, RGB gives test joint $\mathrm{F1}@5^\circ$ 82.774\% and MAE90 $3.675^\circ$, slightly better than fusion's 82.744\% and $3.708^\circ$; its validation joint F1 also leads the table.
Joint F1 increases with tolerance (Fig.~\ref{fig:fulltask-thresholds}): five thresholds share matches, admitting more correct-class objects by tilt. CoLSI-Net trails SegNeXt-B slightly at validation $\mathrm{F1}@2^\circ$ and $\mathrm{F1}@3^\circ$ and test $\mathrm{F1}@2^\circ$; Fig.~\ref{fig:standard-chain-decomposition}(a) gives other differences.

Table~\ref{tab:landing-grade-results} applies study-defined safe, cautious, and unsafe thresholds; misses, wrong classes, and invalid tilts are failures. Most valid outputs agree with truth, with bidirectional class-boundary errors. Validation and test classify 6 and 8 unsafe objects as safe, respectively. These two-boundary errors affect pre-landing decisions and merit assessment with mean angular error and class confusion.

\begin{table*}[pos=tb]
 \centering
 \caption{Object-level landing slope classification by CoLSI-Net on the simulated data. Rows indicate ground-truth slope classes, and the Safe, Cautious, and Unsafe columns indicate predicted classes, using the thresholds in Table~\ref{tab:landing-status}. Parentheses give validation and test object counts, respectively. Failed combines missed objects, incorrect marker classes, and invalid tilts.}
 \label{tab:landing-grade-results}
 \colsiTableBody
 \begin{tabular*}{\linewidth}{@{\extracolsep{\fill}}lrrrrr@{}}
 \toprule
 \multirow{2}{*}{True slope class} & \multicolumn{3}{c}{Predicted slope class} & \multirow{2}{*}{Failed} & \multirow{2}{*}{Total} \\
 \cmidrule(lr){2-4}
  & Safe & Cautious & Unsafe & & \\
 \midrule
 Safe     & (796, 798) & (145, 187) & (3, 0)         & (6, 5)   & (950, 990) \\
 Cautious & (98, 64)   & (685, 711) & (114, 172)     & (3, 3)   & (900, 950) \\
 Unsafe   & (6, 8) & (89, 72) & (1,257, 1,296) & (18, 14) & (1,370, 1,390) \\
 \midrule
 Total    & (900, 870) & (919, 970) & (1,374, 1,468) & (27, 22) & (3,220, 3,330) \\
 \bottomrule
 \end{tabular*}
\end{table*}

Additional segmentation comparisons are UNetFormer-ResNet18~\citep{wang2022unetformer}, PIDNet-S~\citep{xu2023pidnet}, SegMAN-S~\citep{fu2025segman}, and EoMT~\citep{kerssies2025eomt}. EoMT-Small uses original DINOv2; EoMT-DINOv3 ViT-B uses the authors' subsequent DINOv3~\citep{simeoni2026dinov3} configuration\footnote{DINOv3 model configurations released by the EoMT authors: \url{https://github.com/tue-mps/eomt/blob/master/model_zoo/dinov3.md}.}.
Among 12 models, SegNeXt-B leads validation foreground mIoU at 98.221\% (Table~\ref{tab:seg-history}). Mask2Former-Swin-Small and SegNeXt-B yield test mIoU of 97.917\% and 97.914\% at 61.272\,ms and 32.204\,ms per image, respectively. Comparable accuracy, lower cost, validation performance, and multiscale features favor SegNeXt-B.
Validation and test foreground mIoU stay similar for SegNeXt-B and Mask2Former-Swin-Small; FCN-ResNet50, PSPNet-ResNet50, and EoMT-Small decline more on test (Table~\ref{tab:seg-history}).

\begin{table*}[pos=tb]
 \centering
 \caption{Accuracy and single-image inference cost of 12 segmentation models on the fixed CoLSI-Sim splits. Accuracy is reported as (validation, test), and boundary F1 uses a 2-pixel tolerance. Bold values indicate the best accuracy for each split; the bold model name identifies the segmentation base model used in this study.}
 \label{tab:seg-history}
 \colsiTableBody
 \begin{tabular*}{\linewidth}{@{\extracolsep{\fill}}lrrrrr@{}}
 \toprule
 \multirow{3}{*}{Model} & \multicolumn{2}{c}{Accuracy (val, test)} & \multicolumn{3}{c}{Inference cost} \\
 \cmidrule(lr){2-3}\cmidrule(l){4-6}
  & \shortstack[r]{Foreground mIoU\\(\%) $\uparrow$} & \shortstack[r]{Boundary $F_1$ at 2 px\\(\%) $\uparrow$} & \shortstack[r]{Parameters\\(M) $\downarrow$} & \shortstack[r]{Latency\\(ms) $\downarrow$} & \shortstack[r]{Peak GPU memory\\(GiB) $\downarrow$} \\
 \midrule
 FCN-ResNet50 & (97.796, 86.834) & (98.680, 92.084) & 32.950 & 7.855 & 0.387 \\
 U-Net-ResNet34 & (95.796, 90.104) & (97.157, 92.635) & 24.437 & 7.360 & 0.344 \\
 PSPNet-ResNet50 & (95.763, 84.581) & (96.374, 89.661) & 24.333 & 7.693 & 0.335 \\
 DeepLabV3+-ResNet50 & (95.821, 92.334) & (97.769, 95.129) & 26.679 & 10.309 & 0.377 \\
 SegFormer-B2 & (98.006, 97.546) & (99.170, 98.864) & 27.353 & 20.983 & 0.569 \\
 UNetFormer-ResNet18 & (96.378, 93.451) & (97.898, 94.302) & 11.725 & 10.863 & 0.310 \\
 Mask2Former-Swin-Small & (98.085, \textbf{97.917}) & (99.103, \textbf{99.050}) & 68.721 & 61.272 & 0.636 \\
 PIDNet-S & (92.535, 92.474) & (92.912, 91.596) & 7.718 & 17.298 & 0.258 \\
 SegMAN-S & (98.078, 97.301) & (99.027, 98.787) & 29.404 & 40.129 & 0.390 \\
 EoMT-Small & (95.672, 81.925) & (97.178, 89.121) & 23.928 & 9.834 & 0.431 \\
 EoMT-DINOv3 ViT-B & (97.625, 95.036) & (98.550, 97.228) & 92.329 & 20.029 & 0.830 \\
 \textbf{SegNeXt-B} & (\textbf{98.221}, 97.914) & (\textbf{99.269}, 98.988) & 27.563 & 32.204 & 0.372 \\
 \bottomrule
 \end{tabular*}
\end{table*}

Final CoLSI-Net yields validation and test foreground mIoU of 98.686\% and 98.719\% and boundary F1 of 99.395\% and 99.444\%, respectively. All seven classes have high overlap: test IoU ranges from No-Landing's 98.325\% to Concentric's 99.042\% (Table~\ref{tab:class}). Visible regions include patterns and board base colors.

\begin{table*}[pos=tb]
 \centering
 \caption{IoU for the seven landing marker classes and the foreground macro-average (\%) of the final CoLSI-Net. Each pair reports validation and test values, respectively. Foreground mIoU weights the seven class IoUs equally.}
 \label{tab:class}
 \colsiTableBody
 \fontsize{7.8}{10}\selectfont
 \setlength{\tabcolsep}{1pt}
 \begin{tabular*}{\linewidth}{@{\extracolsep{\fill}}l*{8}{c}@{}}
 \toprule
 \multirow{2}{*}{Model} & \multicolumn{7}{c}{Per-class IoU (\%)} & mIoU (\%) \\
 \cmidrule(lr){2-8}\cmidrule(l){9-9}
 & Circle & Concentric & Crescent & H & No-Landing & T & UAP & Foreground \\
 \midrule
 CoLSI-Net & (98.3,\,98.6) & (98.4,\,99.0) & (99.0,\,98.6) & (99.0,\,98.8) & (98.6,\,98.3) & (98.5,\,98.7) & (99.0,\,98.9) & (98.7,\,98.7) \\
 \bottomrule
 \end{tabular*}
\end{table*}

Five frozen geometry front ends comprise four from Section~\ref{sec:related} plus DA3METRIC-LARGE, Depth Anything 3's monocular metric variant~\citep{lin2025depthanything3}. MoGe-3 leads Table~\ref{tab:geometry} in depth AbsRel (0.573) and valid-normal mean error ($6.230^\circ$). Normal coverage is 98.915\%, and penalized MAE90 is $7.139^\circ$; Metric3Dv2 covers all valid surfaces with normal MAE90 $6.908^\circ$. These ranking differences motivate joint accuracy and coverage reporting (Table~\ref{tab:geometry}).

\begin{table*}[pos=tb]
 \centering
 \caption{Depth and normal estimation results for five frozen geometry front ends on the CoLSI-Sim test set. Metrics aggregate all valid simulated surfaces, including the background, and depth is evaluated at each model's original output scale. Mean and median normal errors are computed over valid predictions; MAE90 includes penalties for invalid predictions. DSINE-v02 outputs normals, and its depth cells contain dashes. Bold values indicate the best result for each accuracy metric.}
 \label{tab:geometry}
 \colsiTableBody
 \begin{tabular*}{\linewidth}{@{\extracolsep{\fill}}lrrrrrrrr@{}}
 \toprule
 \multirow{2}{*}{Model} & \multicolumn{4}{c}{Depth} & \multicolumn{4}{c}{Surface normals} \\
 \cmidrule(lr){2-5}\cmidrule(lr){6-9}
  & AbsRel $\downarrow$ & \shortstack[r]{RMSE\\(m) $\downarrow$} & \shortstack[r]{$\delta_1$\\(\%) $\uparrow$} & \shortstack[r]{Coverage\\(\%) $\uparrow$} & \shortstack[r]{Mean error\\(valid, $^\circ$) $\downarrow$} & \shortstack[r]{Median error\\(valid, $^\circ$) $\downarrow$} & \shortstack[r]{MAE90\\($^\circ$) $\downarrow$} & \shortstack[r]{Coverage\\(\%) $\uparrow$} \\
 \midrule
 Metric3Dv2 ViT-S & 0.720 & 5.904 & 0.860 & 100.000 & 6.908 & 5.472 & \textbf{6.908} & 100.000 \\
 UniDepthV2 ViT-S14 & 1.120 & 12.360 & 12.311 & 100.000 & 13.729 & 11.262 & 14.390 & 99.134 \\
 DSINE-v02 & \textemdash & \textemdash & \textemdash & \textemdash & 12.896 & 9.154 & 12.896 & 100.000 \\
 DA3METRIC-LARGE & 0.665 & 5.548 & 3.510 & 100.000 & 12.170 & 10.369 & 12.845 & 99.134 \\
 \textbf{MoGe-3 ViT-L} & \textbf{0.573} & \textbf{5.362} & \textbf{32.320} & 98.915 & \textbf{6.230} & \textbf{5.456} & 7.139 & 98.915 \\
 \bottomrule
 \end{tabular*}
\end{table*}

\begin{table*}[pos=tb]
 \centering
 \caption{Performance of 14 tilt estimation methods given ground-truth ROIs. Parentheses report validation and test results, respectively. Both MAE90 and the success rate within $5^\circ$ use all ground-truth objects in the corresponding split as the denominator. Methods are grouped by input and supervision; bold values indicate the best result within each group for each split.}
 \label{tab:angle}
 \colsiTableBody
 \begin{tabular*}{\linewidth}{@{\extracolsep{\fill}}llrr@{}}
 \toprule
 \multirow{2}{*}{Input} & \multirow{2}{*}{Method} & \multicolumn{2}{c}{Results (val, test)} \\
 \cmidrule(l){3-4}
  & & MAE90 ($^\circ$) $\downarrow$ & Success within $5^\circ$ (\%) $\uparrow$ \\
 \midrule
 Training-set prior & Training-set median tilt & (11.152, 10.721) & (24.845, 27.327) \\
 \addlinespace[2pt]
 3D ROI points + gravity & PCA/TLS plane fit & (\textbf{9.618}, \textbf{8.855}) & (42.702, \textbf{43.934}) \\
  & RANSAC plane fit & (9.674, 8.904) & (42.733, 43.453) \\
  & Huber plane fit & (9.650, 8.867) & (\textbf{42.981}, 43.544) \\
 \addlinespace[2pt]
 ROI normals + gravity & Normal second-moment pooling & (10.637, 10.144) & (38.168, 37.568) \\
 \addlinespace[2pt]
 279-D region features & Parameter-matched MLP & (6.523, 6.827) & (50.590, 49.159) \\
  & HGB & (7.101, 6.769) & (48.789, 48.859) \\
  & XGBoost & (7.120, 6.840) & (46.056, 45.405) \\
  & TabM & (\textbf{5.802}, \textbf{6.025}) & (\textbf{55.559}, \textbf{53.333}) \\
  & TabICLv2 & (6.291, 6.531) & (52.484, 49.550) \\
 \addlinespace[2pt]
 \makecell[l]{279-D region features\\(normal supervision)} & Normal MLP + gravity & (6.996, 7.031) & (52.360, 52.252) \\
 \addlinespace[2pt]
 \multirow[t]{3}{*}{\makecell[tl]{RGB crop, intrinsics\\and gravity}} & ResNet18 & (4.471, 4.471) & (67.671, 67.718) \\
  & EfficientNet-B0 & (3.835, 3.994) & (72.826, 71.201) \\
  & \textbf{ConvNeXt-Tiny} & (\textbf{2.552}, \textbf{2.763}) & (\textbf{85.901}, \textbf{84.234}) \\
 \bottomrule
 \end{tabular*}
\end{table*}

\begin{table*}[pos=!t]
 \centering
 \caption{Segmentation accuracy and inference cost of the independent-module configurations and the final CoLSI-Net. The first three rows are the independent configurations, and the last row is the final model. Accuracy is reported as (validation, test); bold values indicate the best accuracy among the four configurations for each split.}
 \label{tab:ablation}
 \colsiTableBody
 \begin{tabular*}{\linewidth}{@{\extracolsep{\fill}}lrrrrr@{}}
 \toprule
 \multirow{3}{*}{Configuration} & \multicolumn{2}{c}{Accuracy (val, test)} & \multicolumn{3}{c}{Inference cost} \\
 \cmidrule(lr){2-3}\cmidrule(l){4-6}
  & \shortstack[r]{Foreground mIoU\\(\%) $\uparrow$} & \shortstack[r]{Boundary $F_1$ at 2 px\\(\%) $\uparrow$} & \shortstack[r]{Parameters\\(M) $\downarrow$} & \shortstack[r]{Latency\\(ms) $\downarrow$} & \shortstack[r]{Peak GPU memory\\(GiB) $\downarrow$} \\
 \midrule
 SegNeXt-B & (98.038, 97.948) & (99.073, 98.980) & 27.563 & 31.192 & 0.372 \\
 SegNeXt-B + QSF & (98.254, 98.440) & (99.149, 99.273) & 28.103 & 37.299 & 0.636 \\
 SegNeXt-B + CFA & (98.561, 98.038) & (99.385, 99.119) & 28.042 & 38.300 & 0.436 \\
 \midrule
 CoLSI-Net~\textit{(Ours)} & (\textbf{98.686}, \textbf{98.719}) & (\textbf{99.395}, \textbf{99.444}) & 28.334 & 43.498 & 0.666 \\
 \bottomrule
 \end{tabular*}
\end{table*}

Given-ROI tilt comparisons use region-feature regressors scikit-learn HGB~\citep{pedregosa2011sklearn}, XGBoost~\citep{chen2016xgboost}, TabM~\citep{gorishniy2025tabm}, TabICLv2~\citep{qu2026tabiclv2}, and RGB regression encoders ResNet18~\citep{he2016resnet}, EfficientNet-B0~\citep{tan2019efficientnet}, ConvNeXt-Tiny~\citep{liu2022convnext} (Table~\ref{tab:angle}).
The selected ConvNeXt-Tiny RGB-ROI head leads the listed RGB methods on ground-truth ROIs (Table~\ref{tab:angle}): validation and test MAE90 are $2.552^\circ$ and $2.763^\circ$, with success within $5^\circ$ of 85.901\% and 84.234\%, respectively. Test MAE90 is $8.855^\circ$ for PCA/TLS; TabM on 279-dimensional region features gives $6.025^\circ$.
Output validity accompanies tilt accuracy: HGB test valid-output rate is 99.940\%, valid-object MAE $6.719^\circ$, MAE90 $6.769^\circ$. For the other listed methods in Table~\ref{tab:angle}, all test outputs are valid, so valid-object MAE equals MAE90. Given-ROI success within $5^\circ$ assesses known targets; predicted-ROI joint F1 also counts misses, wrong classes, and extra objects.

\subsection{Ablation experiments}\label{sec:ablation}\label{sec:discussion}

\begin{colsiWideFigure}
 \centering
 \includegraphics[width=\paperfigurewidth]{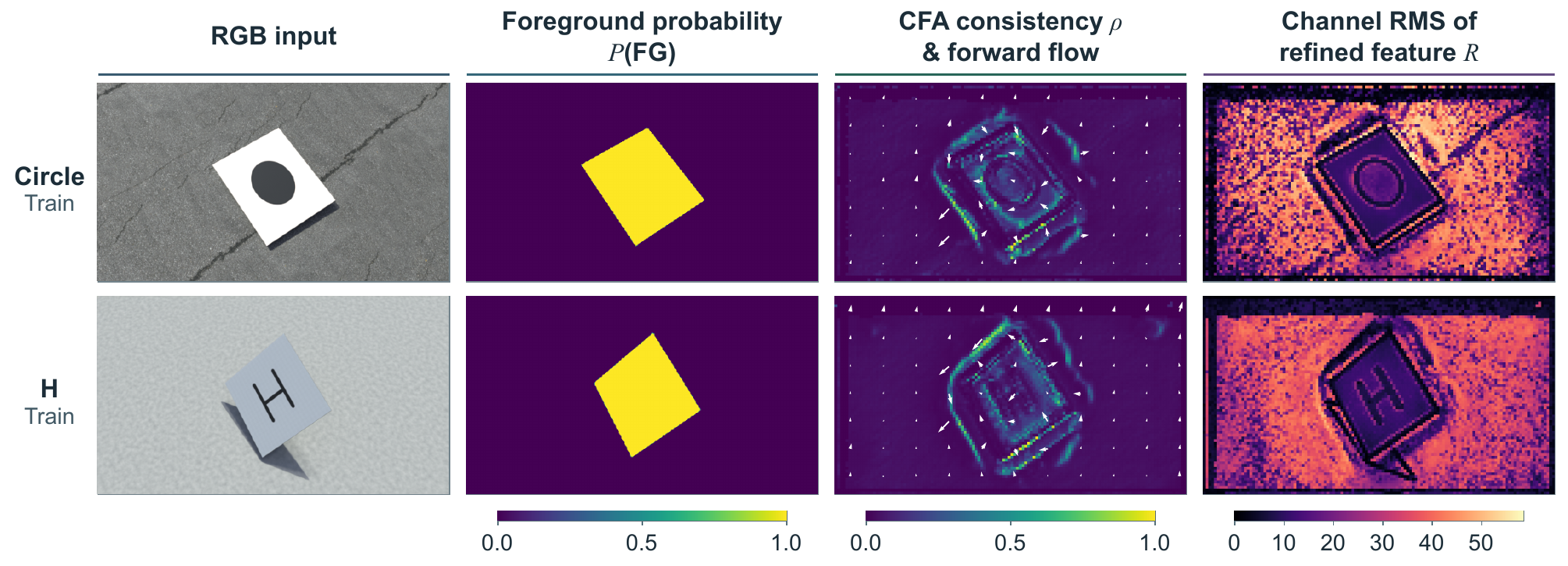}
 \caption{Feature responses of CoLSI-Net on simulated training examples. The upper and lower rows show Circle and H markers, respectively. The four columns show the input RGB image, foreground probability, CFA consistency and forward displacement, and channel root mean square (RMS) of the refined features $R$. Arrows indicate forward correspondence displacements on the $C_1$ grid. Examples in the same column share a color scale and show raw values from a single forward pass, with per-image normalization and smoothing disabled.}
 \label{fig:frozen-response}
\end{colsiWideFigure}

\begin{colsiWideFigure}
 \centering
 \includegraphics[width=\paperfigurewidth]{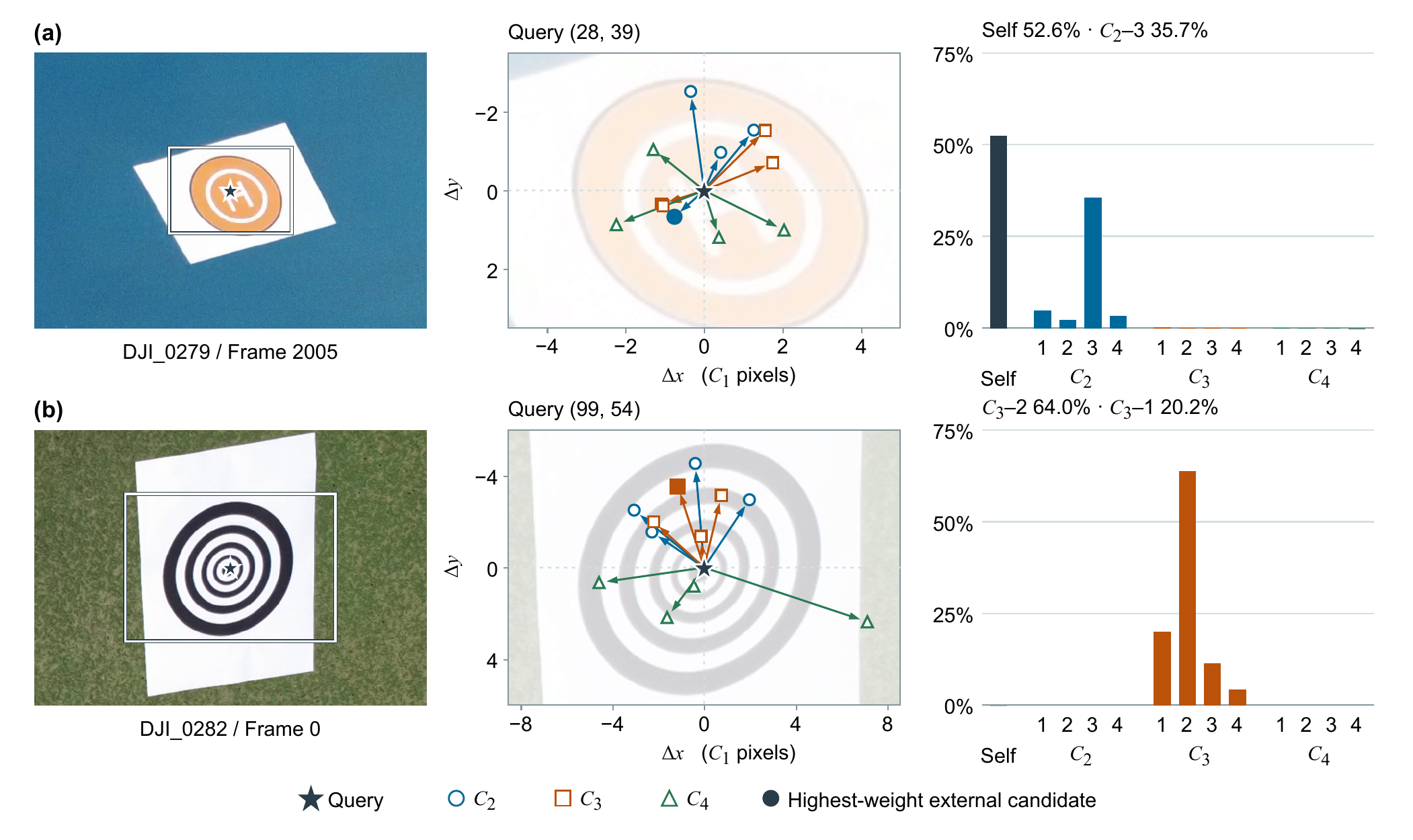}
 \caption{QSF sampling positions and support weights in real images: (a) an H marker and (b) a Concentric marker. The left column marks the query and local region; the middle column shows 12 sampling positions across three scales within the white box; the right column shows weights for the self candidate and four external candidates at each scale. The 13 weights sum to 100\%. The star marks the query, and the solid endpoint identifies the external candidate with the largest weight. Displacements are measured in $C_1$ pixels, with positive horizontal and vertical directions pointing right and down, respectively.}
 \label{fig:qsf-observed}
\end{colsiWideFigure}
CFA and QSF independently extend SegNeXt-B to assess complete visible-region recovery and inference cost. Three independent configurations use 30 epochs; final CoLSI-Net couples both through CCSA over 90 epochs (Table~\ref{tab:ablation}). Both improve foreground mIoU on both splits: CFA raises validation 98.038\% to 98.561\%; QSF raises test 97.948\% to 98.440\%. Each improves the other split with more parameters and higher latency.
SegNeXt-B, its independent variants, and CoLSI-Net contain approximately 27--30 million parameters. Tables~\ref{tab:seg-history} and~\ref{tab:ablation} report latency and peak GPU memory.
CoLSI-Net has 28.334\,M parameters, approximately 2.8\% above independent-module SegNeXt-B's 27.563\,M; latency increases 31.192\,ms to 43.498\,ms (approximately 39.5\%). Separately measured method-comparison SegNeXt-B latency is 32.204\,ms. Unequal parameter and latency increases motivate timing correspondence and support aggregation directly. Final training takes 9.01 hours, peaking at 19.68\,GiB process-allocated GPU memory.

In two simulated training examples (Fig.~\ref{fig:frozen-response}), foreground probabilities cover visible boards, CFA consistency is higher at some patterns and edges, and refined-feature $R$ channel RMS differs between targets and background.
Figure~\ref{fig:qsf-observed} uses one real H and one Concentric frame from CoLSI-RealMarks. The query is the $C_1$ point nearest the candidate-box center; head 0 sampling positions and weights map to the original image. H combines self and shallow support, assigning 52.6\% to itself and 46.4\% to $C_2$ candidates; Concentric assigns over 99.9\% to four deeper $C_3$ candidates.

CoLSI jointly assesses object region, class, and surface orientation. Segmentation selects tilt-estimation objects and defines RGB and geometry support; joint F1 and MAE90 measure correctness and failure cost. With high pixel accuracy, full-task gains mainly accompany fewer misses and class errors. Strict tolerances, same-ROI RGB controls, and slope-class errors prioritize complete recovery, tilt accuracy, and effective geometry use.
Further work can examine consistency priors, self candidates, support capacity, and correspondence positions in boundary refinement. Expanded seven-class real-region labels, per-frame gravity, and local tilt would support multiple seeds and paired resampling by template, scene, or video to characterize training variation and sample dependence. Closed-loop evaluation incorporating platform motion, flight control, and contact conditions would link object geometry to landing decisions and execution.

\section{Conclusions}\label{sec:conclusion}
We introduce CoLSI as an object-level joint perception task and benchmark for cooperative UAV landing, with unified outputs for marker class, complete visible region, gravity-referenced tilt, and slope level. This formulation connects marker recognition to the orientation of its supporting surface, addressing the ambiguity introduced by perspective and camera attitude. The dataset contains seven marker classes and 23,493 images. Simulated ground truth supports quantitative comparison under a shared protocol, while real markers and calibration scenes support response and geometric analysis. $\mathrm{F1}@5^\circ$ and failure-penalized MAE90 evaluate successful predictions together with object failures, linking region recovery and tilt accuracy to full-pipeline performance. By defining the target objects, required inputs, annotations, and scoring rules together, CoLSI provides a common basis for studying surface tilt perception alongside cooperative marker recognition.

\methodname{} uses CFA to establish bidirectional correspondence, QSF to organize dynamic cross-scale support, and CCSA to propagate query context and candidate consistency priors for complete visible region recovery. Combined with MoGe-3, ConvNeXt-Tiny, and a residual MLP, the full baseline achieves 98.72\% foreground mIoU, 83.26\% joint $\mathrm{F1}@5^\circ$, and $3.39^\circ$ MAE90 on the CoLSI dataset. Comparisons with 12 segmentation, 5 geometry, and 14 tilt-estimation methods characterize differences across stages. Error decomposition relates full-task gains to fewer missed detections and class errors, while strict angular tolerances and the same-ROI RGB comparison identify tilt accuracy and effective geometric fusion as priorities for further improvement. Future work will extend semantic and geometric ground truth for real objects, improve adaptation across scenes, and examine training variation and the contributions of individual support mechanisms. Closed-loop evaluation incorporating platform motion, flight control, and contact conditions will assess how object-level surface measurements inform landing decisions and execution.

\section*{CRediT authorship contribution statement}
\textbf{Zhongtian Wang:} Conceptualization, Methodology, Software, Data curation, Investigation, Formal analysis, Validation, Visualization, Writing -- original draft. \textbf{Yiquan Wu:} Supervision, Funding acquisition. \textbf{Shipeng Zhou:} Investigation (assistance with dataset collection).

\section*{Declaration of competing interest}
The authors declare that they have no known competing financial interests or personal relationships that could have appeared to influence the work reported in this paper.

\section*{Acknowledgments}
This work was supported by the National Natural Science Foundation of China (Grant No. 61573183) and the Postgraduate Research and Practice Innovation Program of Jiangsu Province (Grant No. 26CXJH0875).

\section*{Data availability}
The CoLSI dataset and implementation are publicly available at \url{https://github.com/jirouvan/CoLSI}. The repository also provides links to model weights, training and prediction scripts, evaluation programs, and environment configurations. The annotation types and research uses of CoLSI-Sim, CoLSI-RealMarks, and CoLSI-RealCalib are described in Section~\ref{sec:data}. Sources and licenses for third-party components are documented with the code.

\FloatBarrier
\AddToHook{shipout/after}[colsi-last-page-balance]{%
  \ifnum\value{page}=\numexpr\lastpage-1\relax\balance\fi}
\bibliographystyle{template/elsarticle-num}
\bibliography{bibliography/references}
\end{document}